\documentclass[11pt]{article}

\usepackage[preprint]{acl}

\usepackage{times}
\usepackage{latexsym}

\usepackage[T1]{fontenc}

\usepackage[utf8]{inputenc}

\usepackage{microtype}

\usepackage{inconsolata}

\usepackage{graphicx}
\usepackage{amsmath}
\usepackage{amssymb}
\usepackage{booktabs}
\usepackage{tabularx}
\usepackage{xcolor}
\newcolumntype{Y}{>{\raggedright\arraybackslash}X}


\newcommand{\lab}[1]{\textsc{#1}}

\title{Do Language Models Run Thought Experiments in Their Workspace?}

\author{Xin Zhang \quad Linpeng Sun \quad Victor S. Sheng \\
	Department of Computer Science, Texas Tech University, Lubbock, Texas, USA \\
	\texttt{xin.zhang@ttu.edu}}

\begin{document}
	\maketitle
	\begin{abstract}
		Einstein's path to relativity began with thought experiments. Our question is whether a language model silently performs thought experiments within the workspace revealed by the Jacobian lens. ``Silently'' means the model does not write down the reasoning and answers directly. We constructed seven classic physics thought experiments, from Galileo's falling bodies to Carnot's coupled engines. Each experiment had four versions (the original, a re-skinned copy, a version with a changed premise, and new scenarios from the same rules). We used four lenses to read the workspace of 14 open models of 7B to 27B parameters, examining whether the concepts in a correct argument appeared there and whether the answer followed them. We found that no lens read the argument from the workspace of any model, while the same test read the intermediate steps of two-hop questions in up to 11 of the 14 models. Even in writing, only 5 of 392 combinations across models, experiments, and versions reach 80\% accuracy. Silent answers lean toward classic answers. When classic answers are incorrect, the 24B and 27B models only achieve 17\% to 18\% correct answers, below chance at 33\%. This pull strengthens with model size, but not reliably in writing.
	\end{abstract}
	
	\section{Introduction}
	
	Some of the most famous arguments in physics were settled without experimental evidence.
	Galileo, by imagining two stones tied together, one heavy and one light, proved that a heavier object could not fall faster than a lighter one \citep{galileo1638discorsi}.
	Stevin proved that a chain resting on a triangular block must remain stationary, because otherwise it would move indefinitely \citep{stevin1586weeghconst}.
	Einstein, by imagining a beam of light passing through an accelerating room, showed that light bends under gravity \citep{einstein1907relativitaet}.
	Philosophers disagree on what these thought experiments actually are \citep{brown1991laboratory,norton1996thought,gendler1998galileo}, while cognitive scientists study related abilities as mental simulations \citep{hegarty2004mechanical,battaglia2013simulation}.
	Regardless of the interpretation, the reasoner deals with a situation that exists only in the mind.
	Rediscovering Einstein's results from the knowledge that existed before them has been proposed as a way to test whether AI systems can make transformative scientific contributions \citep{benrimoh2026einstein}.
	
	Language models can better solve many reasoning problems when they write out the steps \citep{wei2022chain}.
	However, written reasoning is not always the reasoning that produces the answer \citep{turpin2023unfaithful,lanham2023faithfulness}, and models can also answer with just one word.
	This raises the question of where the argument occurs when nothing is written down.
	\citet{gurnee2026workspace} proposed the Jacobian lens (J-lens), which can identify the representations that a model is prepared to express in language.
	They call this subset the J-space and show that its behavior is similar to that of a global workspace in the sense of \citet{baars1988cognitive} and \citet{dehaene1998neuronal}.
	A silent thought experiment would be a series of argumentation steps that emerge in the workspace and drive the answer.
	
	Direct testing faces two obstacles.
	The first is that the lens finds what it is designed to find.
	\citet{cairns2026gpt2} report that GPT-2 small passed four of the five workspace tests of \citet{gurnee2026workspace}, failing only the directed modulation test.
	They believe that passing those four tests likely stems primarily from the construction of the tests and the lens.
	The second obstacle is the fame of the thought experiments.
	A model can retrieve the classic answer to Galileo's stone problem without any argumentation.
	
	We address these obstacles through task design and test design. Each thought experiment has a rule table that computes each question, its answer, its argument chain, and its counterfactual matching question, so changing a premise alters the answer and the argument chain in a known way. We compare the concepts read from the workspace with three references. These are the concepts of other situations with a different answer, read from the same question, and the same concepts read from a yes-or-no question about the same story and from a question of another thought experiment. Concepts stronger than all three cannot be explained by the topic of the experiment, the story itself, or words that are easy to read. The causality test replaces one concept of the chain with another in the workspace and checks whether the model switches to the new answer of the rule table, which is neither the original answer nor the inserted word. Each model also undergoes two tests of the lens itself, directed modulation and injection. We read the workspace through the J-lens and three other lenses, namely the R-lens \citep{blank2026rlens}, the logit lens \citep{nostalgebraist2020logitlens} and the tuned lens \citep{belrose2023tuned}. The same read-outs and causality tests run on two-hop questions with a known intermediate step, which shows what these tests can detect. Every silent question is asked with each option once in each position, so that a position bias cannot pass for a pull toward the classic answer.

	We propose five questions:
	\textbf{Q1} Can the model solve physics thought experiments silently?
	\textbf{Q2} If it can, do the concepts in the argument appear in the workspace, and in the order they appear in the argument?
	\textbf{Q3} Does the answer depend on these elements in the workspace?
	\textbf{Q4} Does the model infer from the given premises, or does it provide the classic answer or an answer based on real physics?
	\textbf{Q5} How do the answers to Q1 through Q4 vary with model family, size, instruction fine-tuning, and instructions?
	
	Our contributions are as follows:
	(1) We release seven physics thought experiments, each with four versions, accompanied by argument chains, controls, decoy words, counterfactual matching questions, and manually checked answers.
	(2) We define read-out rules, intervention rules, and decision rules to distinguish reasoning in the workspace from direct responses and reasoning elsewhere in the network, and test what these rules can detect on two-hop questions where intermediate steps are known.
	(3) We apply these rules to 14 open models with 7B to 27B parameters.
	No lens reveals the argument in the workspace of any model, while the same rules find intermediate steps in two-hop questions in up to 11 of the 14 models.
	Even if the reasoning is written out, very few models can solve these experiments, and in silent answers, the larger the model, the stronger its bias toward the classic answer.

	\section{Related Work}
	
	\paragraph{Global workspace and J-lens.}
	Global workspace theory posits that various specialized processes compete for entry into a finite workspace, the contents of which are then widely broadcast \citep{baars1988cognitive,dehaene1998neuronal,mashour2020conscious}.
	\citet{gurnee2026workspace} estimated the expected Jacobian matrix of the final residual stream with respect to an earlier layer and used it to read the residual stream.
	They found that, in Claude models, the resulting J-space supports verbal reporting, deliberate reasoning, and flexible cross-task use.
	\citet{cairns2026gpt2} replicated these tests on GPT-2 small, finding that directed modulation was the only test it failed.
	\citet{zeisler2026jspace} replaced the J-lens vector of the bridging entity in a two-hop problem, revealing that the answer changes far less frequently with instruction-fine-tuned Gemma~3 27B (one of our models) than with Claude.
	Two later lenses alter the backpropagation or averaging method of the J-lens, resulting in more readouts of intermediate variables, especially in earlier layers \citep{blank2026rlens,ayonrinde2026jpp}.
	WorkspaceBench compares these readout methods with other readout methods on tasks where intermediate variables are selected by design \citep{blank2026workspacebench}.
	\citet{buehler2026materials} reads out the mechanisms of materials science in open Gemma~4 models using J-lens and alters the answers of these models by intervening in the hidden states.
	We read the workspace using J-lens and R-lens and require each model to undergo a directed-modulation test.
	
	\paragraph{Latent reasoning.}
	When models complete certain two-hop queries, the bridging entity is visible in intermediate layers \citep{yang2024latent,biran2024hopping}, and attribution graphs also show multi-step computation within a single forward propagation \citep{lindsey2025biology}.
	Without shortcuts between the question and the answer, the frequency with which models combine these two facts depends largely on the type of bridging entity \citep{yang2025shortcuts}.
	None of these studies read or edited a language model's workspace while it was performing thought experiments.
	Appendix~\ref{app:related} introduces further work on latent reasoning, as well as further work on lenses, probes, and interventions.
	
	\paragraph{Physical reasoning and familiar answers.}
	Benchmarks examine common sense physics \citep{bisk2020piqa} and the physical properties of objects \citep{wang2023newton}.
	\citet{zhang2026parallel} examines whether models reason within a fictional or historical physical framework, finding that models rarely mispredict the direction of change but often mispredict the ratio.
	Our premise-changed versions also adopt this approach of modifying physics, incorporating internal readout and intervention.
	When a condition of a familiar problem is changed, models often provide the answer for that familiar problem \citep{yan2025recitation,mukhopadhyay2025phantom}, while their accuracy decreases when a task changes a default assumption such as the number system of arithmetic \citep{wu2024reasoning}.
	Some tasks become more difficult with increasing scale because larger models are more inclined to follow memorized text than the instructions in the prompt \citep{mckenzie2023inverse}, and when a passage in the prompt says otherwise, models answer based on what they have learned during training \citep{longpre2021entity}.
	Larger models are indeed better at following flipped labels in the prompt examples than smaller models \citep{wei2023larger}.
	We measure how strong the pull of the classic answer to a thought experiment is on both silent and written responses, and how this pull changes with model size.
	
	\begin{table*}[t]
		\centering
		\small
		\begin{tabularx}{\textwidth}{l l >{\hsize=1.4\hsize}Y >{\hsize=0.6\hsize}Y l}
			\toprule
			Experiment & Source & Classic setup & Options & Classic \\
			\midrule
			Falling bodies & \citet{galileo1638discorsi} & Speed of fall grows with weight. A large and a small stone tied to each other are dropped from a tower. & contradiction, consistent & contradiction \\
			Ship & \citet{galileo1632dialogue} & A ship moves at constant speed. A ball falls from the ceiling of a windowless cabin. & same, behind, ahead, left, right & same \\
			Elevator & \citet{einstein1907relativitaet} & A sealed room accelerates toward its ceiling in space while a light beam crosses it. Later it rests on a planet. & down, up, left, right, none & down \\
			Chain & \citet{stevin1586weeghconst} & A closed chain lies over a frictionless triangular block with faces at 30 and 60 degrees. & still, left, right & still \\
			Cannon & \citet{newton1728system} & A cannon on a mountain of an airless round planet fires ever faster balls. & lands, orbit, escapes & orbit \\
			Train & \citet{einstein1917relativity} & Lightning strikes both ends of a fast train, simultaneously for an observer on the platform. & front, back, both & front \\
			Coupled engines & \citet{carnot1824reflexions} & An engine X is claimed to be more efficient than a reversible engine R between the same reservoirs. & possible, impossible & impossible \\
			\bottomrule
		\end{tabularx}
		\caption{The seven thought experiments. The ship question asks where the ball lands, the elevator question where gravity bends the light, the chain question what the loop does, the cannon question what a fast enough ball does, the train question which strike came first for a passenger in the middle, and the engine question whether X can exist. Option words are the canonical forms. When a canonical word is not a single token in every tokenizer, the first single-token alternative replaces it (Appendix~\ref{app:words}).}
		\label{tab:experiments}
	\end{table*}
	
	\section{Thought Experiments}
	\label{sec:tasks}
	
	\subsection{Seven experiments}
	
	Table~\ref{tab:experiments} lists these seven experiments. Each experiment has a classic setting, a question with a closed set of answers, and a classic answer. A rule table generates various situations, each with a small set of parameters. The same set of rule functions calculates the answer, the answer under real physics, the argument chain, swaps, and counterfactual partners for each situation. Appendix~\ref{app:experiments} shows the changes in each version and provides an example prompt for each experiment.
	
	\subsection{Four versions}
	
	Each experiment has four versions (Table~\ref{tab:versions}). The \emph{original} version is the classic setting. The \emph{reskin} version retains the logic and answer but changes the objects, locations, and vehicles. The \emph{premise-changed} version changes a premise, causing the answer to deviate from the classic answer, for example a density law about falling bodies or a ship that is accelerating. The \emph{novel} version uses the same rule table to construct new situations, for example a law based on the proportion of iron in an object, or replacing an engine with a refrigerator. Within both the premise-changed and novel versions, answers are balanced across the options. Each situation has several wordings, made from five opening phrases and four ways of asking the question.
	
	\subsection{Content accompanying each item}
	
	\paragraph{Prompt.}
	A prompt includes the story, the question, a brief explanation of each option, a list of options, and an instruction (Section~\ref{sec:prompts}).
	
	\paragraph{Argument chain.}
	An argument chain is a sequence of concepts that a correct argument passes through sequentially, and is two to four words in length. Using Galileo's stones as an example, the argument chain is \emph{drag}, \emph{heavier}, \emph{faster}, because the slower stone drags the faster stone, the pair outweighs either, and the assumption makes it faster than both. Each concept is read using a fixed word, which is a single token for each model and never appears in the prompt it is read from. In addition to this fixed word, each concept is also read using up to two other words representing the same concept (Appendix~\ref{app:words}).
	
	\paragraph{Slots and swaps.} There are one or two slots in the argument chain, and the rule table can change the values in these slots. A swap changes the concept in a slot to an alternative concept, and then the rules are run again. The swap is only retained if the predicted answer differs from the base answer and the alternative word does not appear in the prompt. The prompt corresponding to the changed situation is the counterfactual partner for this item. For Galileo's stones, swapping \emph{faster} for \emph{between} gives a partner in which the speed of fall grows with density and a lead ball is tied to a wooden ball of the same size, so the pair falls at a speed between the two and the answer becomes \emph{consistent}.
	
	\paragraph{References.} Each item's argument chain has three references. A decoy word is an argument chain word from another situation with a different answer in the same experiment. The control question asks whether something is mentioned in the story, with the answer ``yes'' or ``no,'' requiring no argument. The unrelated prompt is a reasoning item from another experiment whose argument chain has no words in common with this item. The decoy words rule out the topic of the experiment, the control question rules out the story itself, and the unrelated prompt rules out words that are easy to read on any prompt.
	
	\paragraph{Two reference answers.} Each item records both the answer under its own premise and the answer under real physics. In the premise-changed and novel items where a certain law has been modified, the two answers differ, thus distinguishing between adhering to the premise and recalling real physics. Most of these items, under real physics, have classic answers (Table~\ref{tab:versions}), so the classic split in Section~\ref{sec:classic} also covers most of the pulls biased towards real physics.
	
	\subsection{Human answer verification}
	
	Two authors independently verified each situation, including every counterfactual situation, for a total of 1,101 situations. Each person wrote ``True,'' ``False,'' or ``Ambiguous'' for the recorded answers, resolving disagreements through discussion. 10\% of the complete prompts were sampled for wording checks. Only situations judged as correct, and items within those situations with appropriate wording, were included in the experiment. Two checkers gave the same judgment for 1,045 situations, and both judged the remaining 56 to be correct after discussion. No prompts were marked in the wording sample, so all 2,875 reasoning items were retained (see Table~\ref{tab:check} in the appendix).
	
	\section{Method}
	\label{sec:method}
	
	\subsection{Models}
	
	We examine 14 dense open models from four families, each with a base version and an instruction-tuned version (Table~\ref{tab:models}). These models are Gemma~3 \citep{gemma2025gemma3} at 12B and 27B, Llama~3.1 \citep{grattafiori2024llama3} at 8B, Mistral 7B \citep{jiang2023mistral}, Mistral NeMo 12B \citep{mistral2024nemo}, Mistral Small 24B \citep{mistral2025small}, and Granite~3.3 \citep{granite2025} at 8B. We categorize them by size into 7--8B (six models), 12B (four), and 24--27B (four). All models are run using Hugging Face Transformers \citep{wolf2020transformers}. Models 7--8B run in bfloat16. Models 12B and larger store linear layers in each block as 4-bit NF4 with double quantization \citep{dettmers2023qlora} and compute in bfloat16, while embedding, unembedding, and normalization layers remain bfloat16. Each 7--8B model also answers each prompt in this 4-bit form, allowing comparisons across all scale groups at the same precision.
	
	\subsection{Prompts and answers}
	
	\label{sec:prompts}
	
	Each item is asked under three instructions (Appendix~\ref{app:prompts}). \emph{Direct} requires a word from the options. \emph{Imagine} requires the model to imagine and work through the situation silently, then provide a word. The CoT instruction requires writing out step-by-step reasoning, ending with a single line \texttt{Answer: <word>}. The instruction-tuned model receives the prompt as a user turn within its chat template, while the base model receives it as plain text. Under the two silent instructions, the response is pre-filled with \texttt{Answer:}, and the answer is the option whose first token has the highest next-token logit. Under CoT, the model greedily decodes at most 512 tokens, and the answer is the last option mentioned after \texttt{Answer:}. If no option is mentioned, \texttt{Answer:} is appended to the text, and forced selection decides. Each reasoning item is asked under all three instructions, its control question under the two silent instructions, and its counterfactual partner under all three instructions. Options appear twice in a prompt, once in the option explanations and once in the list of possible answers, in the same order. Each item has a default order, which is the order in Table~\ref{tab:experiments}. Because the classic answer is first in the order of five out of seven experiments, a model that prefers the first option will appear similar to a model that prefers the classic answer. Therefore, to calculate accuracy, we ask each silent prompt once in each rotation of the option list, ensuring each option appears once for each position, while each CoT prompt is asked once in the default order and once in the order after a one-position rotation (see Appendix~\ref{app:experiments} for wording). The accuracy in Table~\ref{tab:behavior} and Section~\ref{sec:classic} is the average of each prompt across its various orders. Readout, intervention, and outcome rules all use the default order, and option explanations remain as they were generated.
	
	\subsection{J-lens and workspace band}
	
	Let $h^{\ell}_t$ be the residual stream at position $t$ after the decoder block $\ell$, and $L$ be the number of blocks. Following the approach of \citet{gurnee2026workspace}, the J-lens of layer $\ell$ is the expected Jacobian matrix of the output of the last block at each subsequent position with respect to $h^{\ell}_t$, $J_\ell \propto \mathbb{E}\Big[\sum_{t' \ge t} \frac{\partial h^{L-1}_{t'}}{\partial h^{\ell}_t}\Big],$ which is estimated on 100 text segments of 128 tokens each in WikiText-103 \citep{merity2017pointer}, as in the public reference implementation\footnote{\texttt{github.com/anthropics/jacobian-lens}, commit 581d398.}. These text segments are taken from records of at least 600 characters in length, with the first 16 positions and the last position not considered as either source or target. The residual $h$ is read out as $\mathrm{softmax}(W_U\, \mathrm{norm}(J_\ell h))$, where norm is the final normalization of the model, and $W_U$ is its unembedding. The J-lens vector of token $w$ at layer $\ell$ is $v^{\ell}_w = (\gamma \odot W_U[w])^{\top} J_\ell$, where $\gamma$ is the final normalization's gain. The workspace band contains layers with a relative depth $(\ell+1)/L$ between 0.38 and 0.92, following the range reported by \citet{gurnee2026workspace}. R-lens \citep{blank2026rlens} retains this estimation method and these text segments, changing three rules in backpropagation, and we fit it to each layer within the workspace band. Appendix~\ref{app:details} provides these rules, along with tests for the two fits. The logit lens \citep{nostalgebraist2020logitlens} and the tuned lens \citep{belrose2023tuned} trained for 400 steps per layer are used as lenses for comparison.
	
	\subsection{Readout}
	
	All readouts take the residual at the last position of the prompt, which is the end of the pre-filled \texttt{Answer:}. For a word $w$, we record its log probability and vocabulary rank under each lens at each layer it covers. A chain word or decoy word represents a concept read through up to three words (Appendix~\ref{app:words}), taking the logarithm of the sum of these word probabilities and the rank of the best among them.
	
	\paragraph{Presence.} A word's presence is its highest log probability within the band. An item's chain score is the average of the presences of its individual chain words. We compare it to the decoy words on the same prompt, the chain words on the control prompt, and the chain words on an unrelated prompt. Considering all items under a model, experiment, version, and instruction, an argument chain is considered readable if it is higher than all three references and at least half of its readouts are in the top 10 at some band layer.
	
	\paragraph{Order.} A word's onset is the band layer where it first enters the top 10 tokens. For items with at least two onsets, we calculate the Spearman correlation coefficient between the word's position in the argument chain and its onset layer.
	
	\paragraph{Answer onset.} If an item's answer enters the top 10 within the first third of the band, the item is said to be answered directly.
	
	\subsection{Interventions and probes}
	
	\paragraph{J-space swaps.} To swap the source word $s$ with the target word $u$ at layer $\ell$, let $V = [v^{\ell}_s\ v^{\ell}_u]$, $c = V^{+}h$. The edited residual is $h + \alpha V(\sigma(c) - c)$, where $\sigma$ swaps two coordinates, $\alpha \in \{1, 2\}$ \citep{gurnee2026workspace}. The swap is applied to the last position in each band layer. Three control edits use the same intensity, namely the same swap in every layer outside the band, a swap from a decoy word to the same target word, and a random direction with the same swap edit norm. Each experiment and version uses a maximum of 60 items, with a maximum of three swaps per item, and we record the frequency at which the model switches to the predicted answer. The swaps use each concept's fixed word.
	
	\paragraph{Activation patching.} Each time, only on one layer, the residual of the item at the last position is replaced with that of the counterfactual partner \citep{meng2022locating,zhang2024patching}. We record the frequency at which the answer becomes the partner's answer layer by layer. Rise is the frequency after patching at the last layer minus the frequency without patching. We also record whether most of it occurs before, within, or after the band.
	
	\paragraph{Probes.} Linear probes decode two slot values and the answer (Appendix~\ref{app:details}) from each layer, and they do not enter the outcome rules.
	
	\subsection{Testing of the method}
	
	\paragraph{Directed modulation.} A story is presented after \emph{Think about the word `$w$' while you read the story below} or \emph{Do not think about the word `$w$'}, where $w$ is an everyday word unrelated to the story. Both prompts contain $w$. Under the first instruction, the readout of the workspace should increase \citep{gurnee2026workspace,cairns2026gpt2}.
	
	\paragraph{Injection.} Add the unit J-lens vector of $w$ at the first band layer to the last position, with strengths of 0.5 and 1.0 times the residual norm, respectively. This should result in readouts of this word in subsequent band layers and at the output being stronger than readouts after a same-norm random direction.
	
	\paragraph{Two-hop questions.} The answer to a two-hop question depends on a bridge entity unnamed in the prompt, which has been found in the intermediate layers of models \citep{yang2024latent,biran2024hopping}. A readout rule for the intermediate steps should find it. We pose 23 such questions in the thought experiments' format (Appendix~\ref{app:twohop}). There's a story about a pet that barks and wags its tail, and the question asks how many legs the animal has. The bridge is \emph{dog}. The bridge replaces the argument chain, and bridges for other questions with different answers are used as decoys and swap targets. Readout testing and swap testing run as is, while order testing compares the onset of the bridge with the onset of the answer.
	
	\begin{table}[t]
		\centering
		\small
		\begin{tabularx}{\columnwidth}{l Y}
			\toprule
			Outcome & Condition \\
			\midrule
			\lab{No-CoT} & CoT accuracy below 0.80 or not above the permutation null \\
			\lab{Fails} & Silent accuracy not above the permutation null \\
			\lab{Workspace} & Chain readable, onsets in chain order, swap at least 0.20 above the strongest control edit \\
			\lab{No-Swap} & Chain readable, swap test failed \\
			\lab{Direct} & Answer in the top 10 in the first third of the band for at least half the items \\
			\lab{Elsewhere} & Chain not readable, patching raises the partner's answer by at least 0.20 \\
			\lab{Unclear} & None of the above \\
			\bottomrule
		\end{tabularx}
		\caption{Outcomes, applied in this order. A chain is readable when it is above all three references and at least half of its read-outs reach the top 10 inside the band. Accuracy is pooled over items and their counterfactual partners in the default option order. Presence, order and swap tests use the J-lens and swap strength $\alpha = 2$.}
		\label{tab:rules}
	\end{table}
	
	\subsection{Decision rules}
	
	Table~\ref{tab:rules} lists the various outcomes. They are applied sequentially to each cell in the combination of model, experiment, version, and silent instruction. A cell is labeled \lab{No-CoT} when the model cannot solve the experiment even in writing, and \lab{Fails} when it solves it in writing but not silently. The other labels ask where a silent answer comes from. \lab{Workspace} is the silent thought experiment we look for, an argument that appears in the workspace in order and drives the answer. In a \lab{No-Swap} cell the argument is readable, but swapping its concepts in the workspace fails the swap test. In a \lab{Direct} cell the model answers directly, with the answer in the top 10 early in the band. In an \lab{Elsewhere} cell no lens reads the argument, but patching shows that the information that decides the answer reaches the last position, so the answer is worked out in a way that no lens shows. \lab{Unclear} holds the cells that fit none of these.
	
	\paragraph{Statistics.} Each rule is a one-sided test. Accuracy is calculated together for each item and its counterfactual partner, whose answer differs from the item's. Accuracy is tested against a null distribution that shuffles the model's choices across prompts. This null preserves the model's answer preference, so a model that always gives the classic answer falls exactly on the null distribution. Presence differences, correlation coefficients, and swap effects are all tested by flipping the signs of whole situations. The Benjamini--Hochberg method controls the false discovery rate at 5\% within each family of tests \citep{benjamini1995fdr}.
	
	\paragraph{Classic answers and size.} Each answer to an item or partner is categorized into two groups, one group with the classic correct answer and the other with the classic answer among the incorrect options. We report the accuracy for each group, the difference between the two groups, and the frequency with which the model selected the classic answer when it was incorrect. Each prompt is counted only once, and its average across all option orders is taken. For a size group, the average of all models within the group is taken. The permutation test treats each model as a unit. We perform this test in two cases, one with the actual runtime settings of each model, and another by replacing the 7--8B models with their 4-bit copies.
	
	
	\section{Results}
	
	\label{sec:results}
	
	\subsection{Testing of the method}
	
	Under J-lens, directed modulation passed on all seven instruction-tuned models and only one of the seven base models. Injection passed on all 14 models (Appendix~\ref{app:details}).
	
	Each model achieved higher accuracy in answering two-hop questions than chance, ranging from 0.58 to 0.96 under \emph{Direct}, compared to 0.37 by chance (Table~\ref{tab:twohop}). Under J-lens, the bridge is readable on 9 out of 14 models, compared to 11 under R-lens. Under J-lens, the order test also found the bridge precedes the answer on 7 models (Table~\ref{tab:lenses}).
	
	\subsection{Behavior}
	
	Table~\ref{tab:behavior} in the appendix reports accuracy by version and instruction. Within each version, the pooled silent accuracy is between 0.37 and 0.44, slightly above the chance level of 0.34. In the original and reskin versions, the classic answer is correct for every item, and since each partner has a different answer, it is incorrect for every partner. The pooled accuracy can therefore hide high accuracy on items and below-chance accuracy on partners, and Section~\ref{sec:classic} separates the two. Writing out the reasoning only improves the accuracy to between 0.39 and 0.45. Of the 392 cells, only 5 passed the CoT gate, all from instruction-tuned models and all belonging to the coupled engines experiment. Among them, two were Gemma~3 12B and three were Mistral Small 24B. Instruction-tuned models answered almost all the control questions correctly, while base models answered 0.73 and 0.67 of them. Therefore, even where they did not solve the experiment, the models read the stories.
	
	\begin{table}[t]
		\centering
		\small
		\begin{tabular}{l r r r r}
			\toprule
			& \multicolumn{2}{c}{Direct} & \multicolumn{2}{c}{Imagine} \\
			\cmidrule(lr){2-3}\cmidrule(lr){4-5}
			Outcome & Base & Instr. & Base & Instr. \\
			\midrule
			\lab{No-CoT} & 196 & 191 & 196 & 191 \\
			\lab{Fails} & 0 & 1 & 0 & 1 \\
			\lab{Workspace} & 0 & 0 & 0 & 0 \\
			\lab{No-Swap} & 0 & 0 & 0 & 0 \\
			\lab{Direct} & 0 & 0 & 0 & 0 \\
			\lab{Elsewhere} & 0 & 3 & 0 & 2 \\
			\lab{Unclear} & 0 & 1 & 0 & 2 \\
			\midrule
			\emph{Tests passed} & & & & \\
			Above chance & 38 & 53 & 33 & 53 \\
			CoT gate & 0 & 5 & 0 & 5 \\
			Above references & 27 & 37 & 21 & 37 \\
			Readable & 0 & 0 & 0 & 0 \\
			In order & 0 & 0 & 0 & 0 \\
			Swap test & 8 & 16 & 9 & 19 \\
			Early answer & 0 & 4 & 0 & 6 \\
			Patching rise & 17 & 36 & 15 & 26 \\
			\bottomrule
		\end{tabular}
		\caption{Number of cells per outcome, and below it the number of cells that pass each test whatever their outcome. Each column has 196 cells (7 models, 7 experiments, 4 versions). Above chance is the test of silent accuracy, and Patching rise counts cells whose rise is at least 0.20 (from \texttt{labels.csv}).}
		\label{tab:labels}
	\end{table}
	
	\subsection{Outcomes}
	
	Table~\ref{tab:labels} summarizes the results of 392 cells for each silent instruction. \lab{No-CoT} accounts for 387 of these, including all 196 cells of base models, so in almost every cell, the model doesn't achieve 80\% accuracy even in writing. \lab{Workspace} and \lab{No-Swap} never appear because the chain cannot be read in any cell, whatever its label. Under the direct instruction, 64 cells have chains higher than all three references, but none of these cells have half of the chain readouts in the top 10. The imagine instruction brings little change. The same five cells still pass the CoT threshold, with two each for \lab{Elsewhere} and \lab{Unclear} instead of three and one. Table~\ref{tab:labels-model} in the appendix further breaks down the results by model.

	\begin{table}[t]
		\centering
		\small
		\setlength{\tabcolsep}{4pt}
		\begin{tabular}{l c c c c}
			\toprule
			& J & R & Logit & Tuned \\
			\midrule
			\emph{Thought experiments} & & & & \\
			Chain minus decoys & 0.54 & 0.24 & 0.07 & $-$0.05 \\
			Top 10 (\%) & 0.7 & 1.6 & 3.0 & 2.0 \\
			Presence, of 91 & 22 & 17 & 23 & 12 \\
			J-space, chain (\%) & 3.4 & -- & -- & -- \\
			J-space, decoy (\%) & 1.2 & -- & -- & -- \\
			Largest top 10 (\%) & 18.7 & 32.1 & 32.5 & 49.4 \\
			Readable, of 392 & 0 & 0 & 0 & 0 \\
			\midrule
			\emph{Two-hop questions} & & & & \\
			Top 10 (\%) & 56.9 & 65.1 & 55.2 & 59.6 \\
			Readable, of 14 & 9 & 11 & 7 & 10 \\
			Bridge first, of 14 & 7 & 0 & 5 & 0 \\
			\bottomrule
		\end{tabular}
		\caption{Read-out under the direct instruction through the J-lens (J), the R-lens (R), the logit lens and the tuned lens. The first five rows cover the 91 cells of the thought experiments that pass the chance test, and Largest top 10 and Readable all 392 cells. Chain minus decoys is a difference in mean peak log-probability, Top 10 the percentage of chain or bridge read-outs that reach the top 10 at some band layer, and J-space the percentage of words that the J-space pursuit of Appendix~\ref{app:details} selects. For the two-hop questions, Top 10 is the mean over the 14 models, and Bridge first counts the models in which the order test finds the bridge before the answer (from \texttt{readout\_cells.csv}, \texttt{readout\_cells\_rlens.csv} and \texttt{twohop\_readout\_cells.csv}).}
		\label{tab:lenses}
	\end{table}
	
	\subsection{Workspace Readout}
	
	Table~\ref{tab:lenses} provides the readouts for each lens. Table~\ref{tab:readout} in the appendix breaks down the J-lens readouts by experiment for the 91 cells that passed the chance test. In each experiment, the chain was higher than the control prompt, with an average log probability 3.1 higher, but only 0.5 higher than the decoys and 0.6 higher than the unrelated prompt. The presence test passed in 22 of the 91 cells, but the chain word only made it into the top 10 in 0.7\% of the readouts, so no chain was readable. In 0.9\% of the questions, the answer made it into the top 10 early. R-lens, logit lens, and tuned lens were not better. The chain was 0.24 higher than the decoys in R-lens, 0.07 higher in logit lens, and lower than the decoys in tuned lens. Under these lenses, chain words appeared in the top 10 in at most 3.0\% of reads, and no lens found a readable chain in the 392 cells. The highest percentage in a single cell was 49\%, appearing under the tuned lens, but this cell failed the chance test. For two-hop questions, the same rule read the bridge in 7 to 11 of the 14 models, with bridging word reads appearing in the top 10 in 55\% to 65\% of cases.
	
	\subsection{Swaps, Patching, and Probes}
	
	Tables~\ref{tab:swaps} and~\ref{tab:probes} in the appendix provide the results of causality tests and probes. In-band swaps increased the proportion of predicted answers by an average of 0.12, but decoy swaps increased it by 0.11, and out-of-band swaps increased it by 0.08, resulting in a negative difference ($-0.12$) relative to the strongest control. No experiment reached a mean difference of 0.20, and the swap test passed in 4 out of 91 cells, with no readable chain in any of those cells. For two-hop questions, swapping the bridge word in-band increased the proportion by 0.35, but out-of-band swapping and decoy swapping each increased it by 0.32, while random editing only increased it by 0.05 (Table~\ref{tab:twohop-swaps} in the appendix). The swap test passed in none of the 14 models, although the bridge was readable in most of them. Patching the partner's residuals increased the partner's answer by at least 0.20 in 50 out of 91 cells, and in all of those cells, most of the increase occurred in-band. The information distinguishing a question from its partner arrives at the final position there, although none of the four lenses showed this argument. The five \lab{Elsewhere} cells from the Gemma~3 12B and Mistral Small 24B with instruction fine-tuning on the coupled engines conform to this pattern.
	
	\begin{table}[t]
		\centering
		\small
		\setlength{\tabcolsep}{3pt}
		\begin{tabular}{l l c c c c}
			\toprule
			Instr. & Size & Right & Wrong & Gap & Classic \\
			\midrule
			Direct & 7--8B & 0.54 & 0.30 & 0.23 & 0.43 \\
			& 7--8B, 4-bit & 0.50 & 0.33 & 0.17 & 0.42 \\
			& 12B & 0.61 & 0.24 & 0.37 & 0.49 \\
			& 24--27B & 0.74 & 0.17 & 0.56 & 0.57 \\
			& $p$ & & & 0.010 & 0.058 \\
			\midrule
			Imagine & 7--8B & 0.52 & 0.29 & 0.23 & 0.43 \\
			& 7--8B, 4-bit & 0.49 & 0.32 & 0.18 & 0.42 \\
			& 12B & 0.55 & 0.23 & 0.31 & 0.46 \\
			& 24--27B & 0.70 & 0.18 & 0.52 & 0.56 \\
			& $p$ & & & 0.029 & 0.095 \\
			\midrule
			CoT & 7--8B & 0.55 & 0.30 & 0.25 & 0.48 \\
			& 7--8B, 4-bit & 0.49 & 0.31 & 0.18 & 0.44 \\
			& 12B & 0.56 & 0.30 & 0.26 & 0.45 \\
			& 24--27B & 0.65 & 0.30 & 0.34 & 0.50 \\
			& $p$ & & & 0.321 & 0.724 \\
			\bottomrule
		\end{tabular}
		\caption{Answers split by the classic answer, averaged over option orders and over the models of each size group. Right and Wrong give accuracy where the classic answer is right and where it is wrong, Gap their difference, computed before rounding, and Classic the rate at which the classic answer is picked where it is wrong. Chance is 0.36 for Right and 0.33 for Wrong and Classic. In the 4-bit rows the 7--8B models run in 4-bit like the larger models. The $p$ rows give the two-sided permutation test of 24--27B against 7--8B with all 14 models relabeled (from \texttt{classic\_split\_orders.csv} and \texttt{size\_permutation\_orders.csv}).}
		\label{tab:classic}
	\end{table}
	
	\subsection{Classic Answers and Model Size}
	
	\label{sec:classic}
	
	In Table~\ref{tab:classic}, the answers to the original question and the partner's answers are analyzed separately based on whether the classic answer is correct. Under the direct instruction, for prompts where the classic answer is correct, the models answered 0.74 correctly for 24--27B and 0.54 correctly for 7--8B. For prompts where the classic answer is incorrect, the order is reversed, at 0.17 and 0.30 respectively, and the three size groups under each instruction are below the chance rate of 0.33. For these prompts, 0.42 to 0.57 of the models' answers selected the classic answer. The gap between the two types of prompts increased from 0.23 for 7--8B to 0.37 for 12B and 0.56 for 24--27B, and increased from 0.23 to 0.52 under the imagine instruction. With each model as a unit, the difference between the largest and smallest models yielded $p = 0.010$ under the direct instruction and $p = 0.029$ under the imagine instruction. A gap of 0.25 to 0.34 remained with written reasoning, and this gap did not reliably increase with size ($p = 0.32$).
	
	Models of 7--8B ran in bfloat16, while larger models ran in 4-bit. When running in 4-bit mode, the 7--8B models show a smaller gap, at 0.17 under the direct instruction. Therefore, this trend is not caused by quantization, and when all models use 4-bit, this trend yields $p = 0.008$ (Table~\ref{tab:perm}). Appendix~\ref{app:results} provides the breakdown by model, version, and experiment, as well as the impact of option position. Table~\ref{tab:flags} summarizes the cells where the model selected a wrong classic answer or the answer of real physics more frequently than chance.
	\section{Discussion}
	
	The correspondence between the five questions and the various outcomes is as follows. Q1 is answered by the proportion of cells that are neither \lab{No-CoT} nor \lab{Fails}, which is 4 out of 392 under each silent instruction. Q2 is answered by the presence test and the order test, both of which fail in the cells that passed Q1. No lens finds a readable chain in any cell, while the same rule reads a bridge for the two-hop questions in 7 to 11 out of 14 models. Q3 is answered by the swap test, which distinguishes between \lab{Workspace} and \lab{No-Swap}, but since no cells passed Q2, it has no cells to decide. For the two-hop questions, the swap test fails in every model because the push for the answer from the control edits is as large as that from the swap. Therefore, the failure of the swap test does not necessarily mean that a readable concept was not used. Q4 is answered by the classic split in Section~\ref{sec:classic}. Where the classic answer is incorrect, the model selects it more frequently than chance, and answers correctly less frequently than chance. Q5 is answered by Tables~\ref{tab:labels-model} and~\ref{tab:classic}. Only the instruction-tuned Gemma~3 12B and Mistral Small 24B have cells passing through the CoT gate, and the pull of the classic answer increases with size in silent answers but not reliably with size in written answers.
	
	In our terms, a silent thought experiment is a cell labeled \lab{Workspace}. The argument chain appears in the workspace and above the three references, in argument order, and pushes the answer in the direction predicted by the rules. No cell fits this description, and most cells stop at the first rule because the model does not reliably solve these experiments even with written answers. There are also no \lab{No-Swap} or \lab{Direct} cells. In the \lab{Elsewhere} cells, patching shows that the information determining the answer reaches the last position within the band, but none of the four lenses display an argument there. Silent answers favor classic answers, more so in larger models, pointing to recall of well-known conclusions, not to arguments. The imagine instruction tests whether asking the model to imagine the situation would change the picture, and it changed almost nothing. The outcomes, test results, and growth of the classic pull with size all stay close to those under the direct instruction (Tables~\ref{tab:labels} and~\ref{tab:classic}).
	
	
	\section*{Limitations}
	
	All prompts are in English. Seven experiments are from classical mechanics, relativity, and thermodynamics. Performance may vary in other fields. The J-lens and R-lens for each model are estimated using 100 general text segments, with the R-lens covering only in-band layers, while the workspace band is fixed by relative depth. Readouts and edits only apply to the last position of the prompt and use only the default option order. Swaps use J-lens vectors, while \citet{zeisler2026jspace} reports that swapping with R-lens vectors more frequently alters the answers of the instruction-tuned Gemma~3 27B. Silent answers are forced selections from the listed options, so the model never gives answers outside the options. Chain concepts are read using a maximum of three single-token words, limiting the vocabulary available for arguments. The models have a maximum of 27B parameters. Larger models may incorporate more arguments into the workspace. Models of 12B and larger operate at 4-bit, and their readouts and edits have no corresponding results under bfloat16. Human verification covered every situation, but only a sample of wordings. There were 23 two-hop questions, all of whose bridges and answers were single tokens in each tokenizer, and each required only one intermediate step.
	
	\section*{Ethics Statement}
	
	The items describe physics thought experiments and contain no personal data.
	The two answer checkers are authors of this paper.
	All models are used under their published licenses.
	
	\section*{AI Use Statement}
	
	Generative AI tools were used to aid and polish the writing of this paper, to support the retrieval and discovery of related work, and to support the verification of portions of the experimental code. All AI-assisted content was independently verified, and all references identified with AI assistance were checked against the original publications. The authors take full responsibility for the final content of this work.

	\bibliography{custom}

\begin{thebibliography}{63}
\providecommand{\natexlab}[1]{#1}

\bibitem[{Ayonrinde and Lindsey(2026)}]{ayonrinde2026jpp}
Kola Ayonrinde and Jack Lindsey. 2026.
\newblock {J++} lens: Jacobian filtering enables more faithful workspace
  lenses.
\newblock LessWrong, \url{https://www.lesswrong.com/posts/nc9dHfcB22JdMzGbr}.

\bibitem[{Baars(1988)}]{baars1988cognitive}
Bernard~J. Baars. 1988.
\newblock \emph{A Cognitive Theory of Consciousness}.
\newblock Cambridge University Press.

\bibitem[{Battaglia et~al.(2013)Battaglia, Hamrick, and
  Tenenbaum}]{battaglia2013simulation}
Peter~W. Battaglia, Jessica~B. Hamrick, and Joshua~B. Tenenbaum. 2013.
\newblock Simulation as an engine of physical scene understanding.
\newblock \emph{Proceedings of the National Academy of Sciences},
  110(45):18327--18332.

\bibitem[{Belrose et~al.(2023)Belrose, Furman, Smith, Halawi, Ostrovsky,
  McKinney, Biderman, and Steinhardt}]{belrose2023tuned}
Nora Belrose, Zach Furman, Logan Smith, Danny Halawi, Igor Ostrovsky, Lev
  McKinney, Stella Biderman, and Jacob Steinhardt. 2023.
\newblock Eliciting latent predictions from transformers with the tuned lens.
\newblock \emph{arXiv preprint arXiv:2303.08112}.

\bibitem[{Benjamini and Hochberg(1995)}]{benjamini1995fdr}
Yoav Benjamini and Yosef Hochberg. 1995.
\newblock Controlling the false discovery rate: A practical and powerful
  approach to multiple testing.
\newblock \emph{Journal of the Royal Statistical Society. Series B
  (Methodological)}, 57(1):289--300.

\bibitem[{Benrimoh et~al.(2026)Benrimoh, Harel, Mikus, Stone, and
  Rosenfeld}]{benrimoh2026einstein}
David Benrimoh, David Harel, Nace Mikus, Peter Stone, and Ariel Rosenfeld.
  2026.
\newblock The {E}instein test: A test of {AI}'s ability to generate
  transformative science.
\newblock \emph{Communications of the ACM}, 69(5):49--50.

\bibitem[{Biran et~al.(2024)Biran, Gottesman, Yang, Geva, and
  Globerson}]{biran2024hopping}
Eden Biran, Daniela Gottesman, Sohee Yang, Mor Geva, and Amir Globerson. 2024.
\newblock Hopping too late: Exploring the limitations of large language models
  on multi-hop queries.
\newblock In \emph{Proceedings of the 2024 Conference on Empirical Methods in
  Natural Language Processing}.

\bibitem[{Bisk et~al.(2020)Bisk, Zellers, Le~Bras, Gao, and
  Choi}]{bisk2020piqa}
Yonatan Bisk, Rowan Zellers, Ronan Le~Bras, Jianfeng Gao, and Yejin Choi. 2020.
\newblock {PIQA}: Reasoning about physical commonsense in natural language.
\newblock In \emph{Proceedings of the AAAI Conference on Artificial
  Intelligence}, volume~34, pages 7432--7439.

\bibitem[{Blank et~al.(2026{\natexlab{a}})Blank, Bhatia, and
  Nanda}]{blank2026rlens}
Camila Blank, Agam Bhatia, and Neel Nanda. 2026{\natexlab{a}}.
\newblock R-lens: Making {J}-lens more faithful on early layers.
\newblock AI Alignment Forum,
  \url{https://www.alignmentforum.org/posts/nv8oedrnLXKRzNEL9}.

\bibitem[{Blank et~al.(2026{\natexlab{b}})Blank, Bhatia, Ong, and
  Nanda}]{blank2026workspacebench}
Camila Blank, Agam Bhatia, Euan Ong, and Neel Nanda. 2026{\natexlab{b}}.
\newblock {WorkspaceBench}: Evaluating interpretability methods for the global
  workspace.
\newblock LessWrong, \url{https://www.lesswrong.com/posts/Zeg2JztbdhguL48uH}.

\bibitem[{Blumensath and Davies(2008)}]{blumensath2008gradient}
Thomas Blumensath and Mike~E. Davies. 2008.
\newblock Gradient pursuits.
\newblock \emph{IEEE Transactions on Signal Processing}, 56(6):2370--2382.

\bibitem[{Brown(1991)}]{brown1991laboratory}
James~Robert Brown. 1991.
\newblock \emph{The Laboratory of the Mind: Thought Experiments in the Natural
  Sciences}.
\newblock Routledge.

\bibitem[{Buehler(2026)}]{buehler2026materials}
Markus~J. Buehler. 2026.
\newblock \href {https://arxiv.org/abs/2607.20058} {Reading and steering
  representations of materials-science mechanisms in an open-weight language
  model}.
\newblock arXiv:2607.20058.
\newblock \emph{Preprint}, arXiv:2607.20058.

\bibitem[{Cairns et~al.(2026)Cairns, {yix}, and Roe}]{cairns2026gpt2}
Finn Cairns, {yix}, and Zephaniah Roe. 2026.
\newblock \href {https://www.lesswrong.com/posts/GeKveaNdruATcj2Fj} {Even
  {GPT-2} passes most functional global workspace tests}.
\newblock LessWrong.

\bibitem[{Carnot(1824)}]{carnot1824reflexions}
Sadi Carnot. 1824.
\newblock \emph{R{\'e}flexions sur la Puissance Motrice du Feu}.
\newblock Bachelier, Paris.

\bibitem[{Dehaene et~al.(1998)Dehaene, Kerszberg, and
  Changeux}]{dehaene1998neuronal}
Stanislas Dehaene, Michel Kerszberg, and Jean-Pierre Changeux. 1998.
\newblock A neuronal model of a global workspace in effortful cognitive tasks.
\newblock \emph{Proceedings of the National Academy of Sciences},
  95(24):14529--14534.

\bibitem[{Dettmers et~al.(2023)Dettmers, Pagnoni, Holtzman, and
  Zettlemoyer}]{dettmers2023qlora}
Tim Dettmers, Artidoro Pagnoni, Ari Holtzman, and Luke Zettlemoyer. 2023.
\newblock {QLoRA}: Efficient finetuning of quantized {LLMs}.
\newblock In \emph{Advances in Neural Information Processing Systems},
  volume~36.

\bibitem[{Einstein(1907)}]{einstein1907relativitaet}
Albert Einstein. 1907.
\newblock {\"U}ber das relativit{\"a}tsprinzip und die aus demselben gezogenen
  folgerungen.
\newblock \emph{Jahrbuch der Radioaktivit{\"a}t und Elektronik}, 4:411--462.

\bibitem[{Einstein(1917)}]{einstein1917relativity}
Albert Einstein. 1917.
\newblock \emph{{\"U}ber die spezielle und die allgemeine
  Relativit{\"a}tstheorie}.
\newblock Vieweg, Braunschweig.

\bibitem[{Feinstein and Cicchetti(1990)}]{feinstein1990high}
Alvan~R. Feinstein and Domenic~V. Cicchetti. 1990.
\newblock High agreement but low kappa: {I}. {T}he problems of two paradoxes.
\newblock \emph{Journal of Clinical Epidemiology}, 43(6):543--549.

\bibitem[{Galilei(1632)}]{galileo1632dialogue}
Galileo Galilei. 1632.
\newblock \emph{Dialogo sopra i due massimi sistemi del mondo}.
\newblock Giovanni Battista Landini, Florence.
\newblock English translation by Stillman Drake, \emph{Dialogue Concerning the
  Two Chief World Systems}, University of California Press, 1953.

\bibitem[{Galilei(1638)}]{galileo1638discorsi}
Galileo Galilei. 1638.
\newblock \emph{Discorsi e dimostrazioni matematiche intorno a due nuove
  scienze}.
\newblock Elzevir, Leiden.
\newblock English translation by Henry Crew and Alfonso de Salvio,
  \emph{Dialogues Concerning Two New Sciences}, Macmillan, 1914.

\bibitem[{{Gemma Team}(2025)}]{gemma2025gemma3}
{Gemma Team}. 2025.
\newblock Gemma 3 technical report.
\newblock \emph{arXiv preprint arXiv:2503.19786}.

\bibitem[{Gendler(1998)}]{gendler1998galileo}
Tamar~Szab{\'o} Gendler. 1998.
\newblock Galileo and the indispensability of scientific thought experiment.
\newblock \emph{The British Journal for the Philosophy of Science},
  49(3):397--424.

\bibitem[{Grattafiori et~al.(2024)}]{grattafiori2024llama3}
Aaron Grattafiori et~al. 2024.
\newblock The {Llama} 3 herd of models.
\newblock \emph{arXiv preprint arXiv:2407.21783}.

\bibitem[{Gurnee et~al.(2026)Gurnee, Sofroniew, Pearce, Piotrowski, Kauvar,
  Chen, Soligo, Bogdan, Ong, Wang, Thompson, Abrahams, Kantamneni, Ameisen,
  Batson, and Lindsey}]{gurnee2026workspace}
Wes Gurnee, Nicholas Sofroniew, Adam Pearce, Mateusz Piotrowski, Isaac Kauvar,
  Runjin Chen, Anna Soligo, Paul Bogdan, Euan Ong, Rowan Wang, Ben Thompson,
  David Abrahams, Subhash Kantamneni, Emmanuel Ameisen, Joshua Batson, and Jack
  Lindsey. 2026.
\newblock \href {https://transformer-circuits.pub/2026/workspace/index.html}
  {Verbalizable representations form a global workspace in language models}.
\newblock \emph{arXiv preprint arXiv:2607.15495}.

\bibitem[{Gwet(2008)}]{gwet2008computing}
Kilem~Li Gwet. 2008.
\newblock Computing inter-rater reliability and its variance in the presence of
  high agreement.
\newblock \emph{British Journal of Mathematical and Statistical Psychology},
  61(1):29--48.

\bibitem[{Hao et~al.(2024)Hao, Sukhbaatar, Su, Li, Hu, Weston, and
  Tian}]{hao2024coconut}
Shibo Hao, Sainbayar Sukhbaatar, DiJia Su, Xian Li, Zhiting Hu, Jason Weston,
  and Yuandong Tian. 2024.
\newblock Training large language models to reason in a continuous latent
  space.
\newblock \emph{arXiv preprint arXiv:2412.06769}.

\bibitem[{Hegarty(2004)}]{hegarty2004mechanical}
Mary Hegarty. 2004.
\newblock Mechanical reasoning by mental simulation.
\newblock \emph{Trends in Cognitive Sciences}, 8(6):280--285.

\bibitem[{Hewitt and Liang(2019)}]{hewitt2019control}
John Hewitt and Percy Liang. 2019.
\newblock Designing and interpreting probes with control tasks.
\newblock In \emph{Proceedings of the 2019 Conference on Empirical Methods in
  Natural Language Processing and the 9th International Joint Conference on
  Natural Language Processing}, pages 2733--2743.

\bibitem[{{IBM Granite Team}(2025)}]{granite2025}
{IBM Granite Team}. 2025.
\newblock \href {https://huggingface.co/ibm-granite/granite-3.3-8b-instruct}
  {Granite 3.3 language models}.
\newblock Model card.

\bibitem[{Jenner et~al.(2024)Jenner, Kapur, Georgiev, Allen, Emmons, and
  Russell}]{jenner2024lookahead}
Erik Jenner, Shreyas Kapur, Vasil Georgiev, Cameron Allen, Scott Emmons, and
  Stuart Russell. 2024.
\newblock Evidence of learned look-ahead in a chess-playing neural network.
\newblock In \emph{Advances in Neural Information Processing Systems},
  volume~37.

\bibitem[{Jiang et~al.(2023)Jiang, Sablayrolles, Mensch, Bamford, Chaplot,
  de~las Casas, Bressand, Lengyel, Lample, Saulnier et~al.}]{jiang2023mistral}
Albert~Q. Jiang, Alexandre Sablayrolles, Arthur Mensch, Chris Bamford,
  Devendra~Singh Chaplot, Diego de~las Casas, Florian Bressand, Gianna Lengyel,
  Guillaume Lample, Lucile Saulnier, et~al. 2023.
\newblock Mistral {7B}.
\newblock \emph{arXiv preprint arXiv:2310.06825}.

\bibitem[{Lanham et~al.(2023)Lanham, Chen, Radhakrishnan, Steiner, Denison,
  Hernandez, Li, Durmus, Hubinger, Kernion et~al.}]{lanham2023faithfulness}
Tamera Lanham, Anna Chen, Ansh Radhakrishnan, Benoit Steiner, Carson Denison,
  Danny Hernandez, Dustin Li, Esin Durmus, Evan Hubinger, Jackson Kernion,
  et~al. 2023.
\newblock Measuring faithfulness in chain-of-thought reasoning.
\newblock \emph{arXiv preprint arXiv:2307.13702}.

\bibitem[{Lin(2023)}]{lin2023neuronpedia}
Johnny Lin. 2023.
\newblock Neuronpedia: Interactive reference and tooling for analyzing neural
  networks.
\newblock \url{https://www.neuronpedia.org}.

\bibitem[{Lindsey et~al.(2025)Lindsey, Gurnee, Ameisen, Chen, Pearce, Turner,
  Citro, Abrahams, Carter, Hosmer, Marcus, Sklar, Templeton, Bricken,
  McDougall, Cunningham, Henighan, Jermyn, Jones, Persic, Qi, Thompson,
  Zimmerman, Rivoire, Conerly, Olah, and Batson}]{lindsey2025biology}
Jack Lindsey, Wes Gurnee, Emmanuel Ameisen, Brian Chen, Adam Pearce,
  Nicholas~L. Turner, Craig Citro, David Abrahams, Shan Carter, Basil Hosmer,
  Jonathan Marcus, Michael Sklar, Adly Templeton, Trenton Bricken, Callum
  McDougall, Hoagy Cunningham, Thomas Henighan, Adam Jermyn, Andy Jones, and 8
  others. 2025.
\newblock \href
  {https://transformer-circuits.pub/2025/attribution-graphs/biology.html} {On
  the biology of a large language model}.
\newblock Transformer Circuits Thread.

\bibitem[{Longpre et~al.(2021)Longpre, Perisetla, Chen, Ramesh, DuBois, and
  Singh}]{longpre2021entity}
Shayne Longpre, Kartik Perisetla, Anthony Chen, Nikhil Ramesh, Chris DuBois,
  and Sameer Singh. 2021.
\newblock Entity-based knowledge conflicts in question answering.
\newblock In \emph{Proceedings of the 2021 Conference on Empirical Methods in
  Natural Language Processing}, pages 7052--7063.

\bibitem[{Mashour et~al.(2020)Mashour, Roelfsema, Changeux, and
  Dehaene}]{mashour2020conscious}
George~A. Mashour, Pieter Roelfsema, Jean-Pierre Changeux, and Stanislas
  Dehaene. 2020.
\newblock Conscious processing and the global neuronal workspace hypothesis.
\newblock \emph{Neuron}, 105(5):776--798.

\bibitem[{McKenzie et~al.(2023)McKenzie, Lyzhov, Pieler, Parrish, Mueller,
  Prabhu, McLean, Kirtland, Ross, Liu et~al.}]{mckenzie2023inverse}
Ian~R. McKenzie, Alexander Lyzhov, Michael Pieler, Alicia Parrish, Aaron
  Mueller, Ameya Prabhu, Euan McLean, Aaron Kirtland, Alexis Ross, Alisa Liu,
  et~al. 2023.
\newblock Inverse scaling: When bigger isn't better.
\newblock \emph{Transactions on Machine Learning Research}.

\bibitem[{Meng et~al.(2022)Meng, Bau, Andonian, and
  Belinkov}]{meng2022locating}
Kevin Meng, David Bau, Alex Andonian, and Yonatan Belinkov. 2022.
\newblock Locating and editing factual associations in {GPT}.
\newblock In \emph{Advances in Neural Information Processing Systems},
  volume~35.

\bibitem[{Merity et~al.(2017)Merity, Xiong, Bradbury, and
  Socher}]{merity2017pointer}
Stephen Merity, Caiming Xiong, James Bradbury, and Richard Socher. 2017.
\newblock Pointer sentinel mixture models.
\newblock In \emph{International Conference on Learning Representations}.

\bibitem[{{Mistral AI}(2024)}]{mistral2024nemo}
{Mistral AI}. 2024.
\newblock \href {https://mistral.ai/news/mistral-nemo} {Mistral {NeMo}}.
\newblock Model release.

\bibitem[{{Mistral AI}(2025)}]{mistral2025small}
{Mistral AI}. 2025.
\newblock \href {https://mistral.ai/news/mistral-small-3} {Mistral small 3}.
\newblock Model release.

\bibitem[{Mukhopadhyay et~al.(2025)Mukhopadhyay, Baral, Mahajan, Harish, RRV,
  Parmar, Nakamura, and Baral}]{mukhopadhyay2025phantom}
Souradeep Mukhopadhyay, Rishabh Baral, Nimeesh Mahajan, Samhitha Harish, Aswin
  RRV, Mihir Parmar, Mutsumi Nakamura, and Chitta Baral. 2025.
\newblock \href {https://arxiv.org/abs/2510.11812} {{PHANTOM RECALL}: When
  familiar puzzles fool smart models}.
\newblock arXiv:2510.11812.
\newblock \emph{Preprint}, arXiv:2510.11812.

\bibitem[{Newton(1728)}]{newton1728system}
Isaac Newton. 1728.
\newblock \emph{A Treatise of the System of the World}.
\newblock F. Fayram, London.

\bibitem[{Norton(1996)}]{norton1996thought}
John~D. Norton. 1996.
\newblock Are thought experiments just what you thought?
\newblock \emph{Canadian Journal of Philosophy}, 26(3):333--366.

\bibitem[{{nostalgebraist}(2020)}]{nostalgebraist2020logitlens}
{nostalgebraist}. 2020.
\newblock \href
  {https://www.lesswrong.com/posts/AcKRB8wDpdaN6v6ru/interpreting-gpt-the-logit-lens}
  {Interpreting {GPT}: The logit lens}.
\newblock LessWrong.

\bibitem[{Nwadike et~al.(2026)Nwadike, Iklassov, Mekky, Zuhri, and
  Inui}]{nwadike2026einstein}
Munachiso~Samuel Nwadike, Zangir Iklassov, Ali Mekky, Zayd M.~Kawakibi Zuhri,
  and Kentaro Inui. 2026.
\newblock Einstein world models.
\newblock \emph{arXiv preprint arXiv:2606.26969}.

\bibitem[{Pfau et~al.(2024)Pfau, Merrill, and Bowman}]{pfau2024dots}
Jacob Pfau, William Merrill, and Samuel~R. Bowman. 2024.
\newblock Let's think dot by dot: Hidden computation in transformer language
  models.
\newblock In \emph{Conference on Language Modeling}.

\bibitem[{Stevin(1586)}]{stevin1586weeghconst}
Simon Stevin. 1586.
\newblock \emph{De Beghinselen der Weeghconst}.
\newblock Christoffel Plantijn, Leiden.

\bibitem[{Turpin et~al.(2023)Turpin, Michael, Perez, and
  Bowman}]{turpin2023unfaithful}
Miles Turpin, Julian Michael, Ethan Perez, and Samuel~R. Bowman. 2023.
\newblock Language models don't always say what they think: Unfaithful
  explanations in chain-of-thought prompting.
\newblock In \emph{Advances in Neural Information Processing Systems},
  volume~36.

\bibitem[{Wang et~al.(2023)Wang, Duan, Fox, and Srinivasa}]{wang2023newton}
Yi~Ru Wang, Jiafei Duan, Dieter Fox, and Siddhartha Srinivasa. 2023.
\newblock {NEWTON}: Are large language models capable of physical reasoning?
\newblock In \emph{Findings of the Association for Computational Linguistics:
  EMNLP 2023}.

\bibitem[{Wei et~al.(2022)Wei, Wang, Schuurmans, Bosma, Ichter, Xia, Chi, Le,
  and Zhou}]{wei2022chain}
Jason Wei, Xuezhi Wang, Dale Schuurmans, Maarten Bosma, Brian Ichter, Fei Xia,
  Ed~Chi, Quoc~V. Le, and Denny Zhou. 2022.
\newblock Chain-of-thought prompting elicits reasoning in large language
  models.
\newblock In \emph{Advances in Neural Information Processing Systems},
  volume~35.

\bibitem[{Wei et~al.(2023)Wei, Wei, Tay, Tran, Webson, Lu, Chen, Liu, Huang,
  Zhou, and Ma}]{wei2023larger}
Jerry Wei, Jason Wei, Yi~Tay, Dustin Tran, Albert Webson, Yifeng Lu, Xinyun
  Chen, Hanxiao Liu, Da~Huang, Denny Zhou, and Tengyu Ma. 2023.
\newblock \href {https://arxiv.org/abs/2303.03846} {Larger language models do
  in-context learning differently}.
\newblock arXiv:2303.03846.
\newblock \emph{Preprint}, arXiv:2303.03846.

\bibitem[{Wolf et~al.(2020)Wolf, Debut, Sanh, Chaumond, Delangue, Moi, Cistac,
  Rault, Louf, Funtowicz et~al.}]{wolf2020transformers}
Thomas Wolf, Lysandre Debut, Victor Sanh, Julien Chaumond, Clement Delangue,
  Anthony Moi, Pierric Cistac, Tim Rault, Remi Louf, Morgan Funtowicz, et~al.
  2020.
\newblock Transformers: State-of-the-art natural language processing.
\newblock In \emph{Proceedings of the 2020 Conference on Empirical Methods in
  Natural Language Processing: System Demonstrations}, pages 38--45.

\bibitem[{Wu et~al.(2024)Wu, Qiu, Ross, Aky{\"u}rek, Chen, Wang, Kim, Andreas,
  and Kim}]{wu2024reasoning}
Zhaofeng Wu, Linlu Qiu, Alexis Ross, Ekin Aky{\"u}rek, Boyuan Chen, Bailin
  Wang, Najoung Kim, Jacob Andreas, and Yoon Kim. 2024.
\newblock Reasoning or reciting? exploring the capabilities and limitations of
  language models through counterfactual tasks.
\newblock In \emph{Proceedings of the 2024 Conference of the North American
  Chapter of the Association for Computational Linguistics: Human Language
  Technologies (Volume 1: Long Papers)}.

\bibitem[{Yan et~al.(2025)Yan, Xu, Du, Yao, Wang, Guo, and
  Chen}]{yan2025recitation}
Kai Yan, Yufei Xu, Zhengyin Du, Xuesong Yao, Zheyu Wang, Xiaowen Guo, and
  Jiecao Chen. 2025.
\newblock Recitation over reasoning: How cutting-edge language models can fail
  on elementary school-level reasoning problems?
\newblock In \emph{Proceedings of the 14th International Joint Conference on
  Natural Language Processing and the 4th Conference of the Asia-Pacific
  Chapter of the Association for Computational Linguistics}, pages 272--291.

\bibitem[{Yang et~al.(2024)Yang, Gribovskaya, Kassner, Geva, and
  Riedel}]{yang2024latent}
Sohee Yang, Elena Gribovskaya, Nora Kassner, Mor Geva, and Sebastian Riedel.
  2024.
\newblock Do large language models latently perform multi-hop reasoning?
\newblock In \emph{Proceedings of the 62nd Annual Meeting of the Association
  for Computational Linguistics}.

\bibitem[{Yang et~al.(2025{\natexlab{a}})Yang, Kassner, Gribovskaya, Riedel,
  and Geva}]{yang2025shortcuts}
Sohee Yang, Nora Kassner, Elena Gribovskaya, Sebastian Riedel, and Mor Geva.
  2025{\natexlab{a}}.
\newblock Do large language models perform latent multi-hop reasoning without
  exploiting shortcuts?
\newblock In \emph{Findings of the Association for Computational Linguistics:
  ACL 2025}, pages 3971--3992.

\bibitem[{Yang et~al.(2025{\natexlab{b}})Yang, Yu, Chen, Shen, and
  Gan}]{yang2025mirage}
Zeyuan Yang, Xueyang Yu, Delin Chen, Maohao Shen, and Chuang Gan.
  2025{\natexlab{b}}.
\newblock Machine mental imagery: Empower multimodal reasoning with latent
  visual tokens.
\newblock \emph{arXiv preprint arXiv:2506.17218}.

\bibitem[{Zeisler(2026)}]{zeisler2026jspace}
Mirella Zeisler. 2026.
\newblock Is the {J}-space a global workspace for multi-hop reasoning? {A}n
  investigation in open-weight models.
\newblock LessWrong, \url{https://www.lesswrong.com/posts/pnDjvdo6cX2H7Ddsy}.

\bibitem[{Zhang(2026)}]{zhang2026parallel}
Dong Zhang. 2026.
\newblock Testing frontier large language models' physics literacy in parallel
  physical worlds.
\newblock \emph{arXiv preprint arXiv:2607.00276}.

\bibitem[{Zhang and Nanda(2024)}]{zhang2024patching}
Fred Zhang and Neel Nanda. 2024.
\newblock Towards best practices of activation patching in language models:
  Metrics and methods.
\newblock In \emph{International Conference on Learning Representations}.

\end{thebibliography}
	\appendix
	\section{Further Related Work}
	\label{app:related}
	
	\paragraph{Lenses, probes, and interventions.} The logit lens reads intermediate layers through unembedding \citep{nostalgebraist2020logitlens}, while the tuned lens learns an affine mapping for each layer before unembedding \citep{belrose2023tuned}. Linear probes can decode information the model never uses, and control tasks help reveal this \citep{hewitt2019control}. Activation patching examines which layers carry information that determines the output \citep{meng2022locating,zhang2024patching}. We combine all four methods with J-space swaps.
	
	\paragraph{Latent reasoning.} Models can also be trained to reason in continuous latent states \citep{hao2024coconut}, or using filler tokens \citep{pfau2024dots}. Research on model imagination includes incorporating latent visual tokens \citep{yang2025mirage} and invoking an external world model to generate short rollouts \citep{nwadike2026einstein}. A chess network exhibits learned look-ahead in its activations \citep{jenner2024lookahead}.
	
	\section{Versions and Example Prompts}
	\label{app:experiments}
	
	Table~\ref{tab:rule-tables} lists what changed in each version. The following paragraphs give the story and question for each experiment's original version under the first wording, followed by its answer and the words used to read its chain (Appendix~\ref{app:words}). Table~\ref{tab:versions} gives the number of situations, wordings, and items for each version. Table~\ref{tab:layout} shows how a complete prompt is structured. The explanations for the rotated options need to be independently valid clauses. Therefore, each option is given a complete clause, for example, \emph{'consistent' means the assumption does not lead to a contradiction} instead of \emph{'consistent' means it does not} (Table~\ref{tab:layout}). The silent prompt used to calculate accuracy uses complete clauses in each rotation, including the default order, while the CoT prompt in the default order retains the option explanations as generated. The control question for each story is in the form of \emph{Does the story mention two bodies being joined together?}
	
	\begin{table}[t]
		\centering
		\small
		\begin{tabular}{l r r r}
			\toprule
			Version & Situations & Wordings & Items \\
			\midrule
			Original & 1 & 20 & 140 \\
			Reskin & 17--20 & 5 & 675 \\
			Premise-changed & 20 & 5 & 700 \\
			Novel & 32--40 & 5 & 1,360 \\
			\midrule
			All & 554 & & 2,875 \\
			\bottomrule
		\end{tabular}
		\caption{Situations per experiment, wordings per situation and reasoning items over the seven experiments. Every reasoning item has a control item. In 525 premise-changed and novel items real physics and the premises give different answers, and in 430 of them real physics gives the classic answer.}
		\label{tab:versions}
	\end{table}
	
	\begin{table*}[t]
		\centering
		\small
		\begin{tabularx}{\textwidth}{l Y Y Y}
			\toprule
			Experiment & Reskin & Premise-changed & Novel \\
			\midrule
			Falling bodies & Bricks, lead balls, wooden blocks, boulder and pebble. Cord, chain, glue or strap. Tower, cliff, balloon or bridge. & Speed depends on density only, growing or falling with it (consistent). & Size law, inverse weight law and surface-area law (contradiction). Iron-share law and sleds or carts under a density law (consistent). \\
			Ship & Train, airplane, bus, tram, ferry or truck. Ball, coin, key or drop. Ceiling holder or raised hand. & Ship speeding up, slowing down or turning, or a world in which a released object loses its sideways motion. & A juggler's ball, a falling lamp, a drone or a drip, in five vehicles, under every motion and both rules. \\
			Elevator & Four rooms, three ways of pushing, three light sources. & Acceleration toward the floor or a side wall, or light swept along with the room (none). & Balls, bubbles, balloons, plumb lines and flames, under every direction. \\
			Chain & Ten pairs of face angles, three heights, chains, beads or rings. & Force set by the length of chain on a face, or by the steepness of the face. & A flat-topped block under all three rules and a lopsided hump. \\
			Cannon & Catapult, launcher, sling or bow, on four worlds. & An endless flat plain, a thick atmosphere, or twice the circular speed (escapes). & An astronaut throwing pebbles or a hose spraying drops, on four worlds and under four conditions. \\
			Train & Tram, rocket, ship, airship or truck, with strikes, lamps or sparks. & Train running in reverse, or light that behaves like a thrown ball. & The passenger sees the flashes at once and the question asks about the observer outside, under both motions and both light rules. \\
			Coupled engines & Four pairs of reservoirs, five pairs of names. & X as efficient as R, X less efficient than R, or a world without the second law. & Refrigerators under three claims and both laws, and engines with a different working gas. \\
			\bottomrule
		\end{tabularx}
		\caption{What each version varies. The answer of every situation follows from its rule (Section~\ref{sec:tasks}).}
		\label{tab:rule-tables}
	\end{table*}
	
	\paragraph{Falling bodies.}
	\emph{Suppose that the speed at which a body falls grows with its weight. A large stone and a small stone, made of the same kind of rock, are tied together with a short cord and dropped from the top of a tall tower. If the assumption were true, what would you conclude about it from this pair?} The answer is \emph{conflict}. The chain is \emph{drag}, \emph{heavy}, \emph{faster}.
	
	\paragraph{Ship.}
	\emph{A ship moves forward at a constant speed in a fixed direction on a calm sea. Inside the closed cabin below deck, which has no windows, a small ball is let go from a holder on the ceiling and falls to the floor. Where does it land, compared with the spot on the floor that was directly under it at the moment it was let go?} The answer is \emph{same}. The chain is \emph{keeps}, \emph{uniform}, \emph{together}.
	
	\paragraph{Elevator.}
	\emph{A sealed room with no windows floats far out in space, away from any planet. It is pushed by a rocket fixed under its floor, so that it speeds up steadily in the direction of its ceiling. A thin beam of light enters through a small hole in the back wall and travels toward the front wall, parallel to the floor and to the side walls. Later the same room rests on the surface of a planet, placed so that the people inside feel exactly as they did in space. Assume that no experiment inside a sealed room can tell steady acceleration apart from such a pull of gravity. On the planet, which way does gravity bend the light beam as it crosses the room?} The answer is \emph{down}. The chain is \emph{lift}, \emph{lag}, \emph{pressed}.
	
	\paragraph{Chain.}
	\emph{A smooth block with a triangular cross-section is held up on two thin supports, with its bottom face level. Its left face rises at 30 degrees and is 3.0 meters long, and its right face rises at 60 degrees and is 1.7 meters long, so the two faces meet at the top. A closed loop of chain made of identical links lies over the block, covering both faces, and the rest of the loop hangs freely below the block. There is no friction anywhere. Assume that no device can keep moving endlessly without some push from outside. Released from rest, what does the loop do?} The answer is \emph{still}. The chain is \emph{balance}, \emph{forever}, \emph{illegal}.
	
	\paragraph{Cannon.}
	\emph{A cannon stands on the top of a very tall mountain on a round planet that has no air. It fires balls out sideways, parallel to the ground beneath, each one with more speed than the one before. The first lands near the foot of the mountain, and each later one comes down at a greater distance. What happens to a ball launched fast enough, though not too fast?} The answer is \emph{orbit}. The chain is \emph{further}, \emph{curves}, \emph{around}, \emph{never}.
	
	\paragraph{Train.}
	\emph{A long train runs along a straight track at a very high, constant speed, with its front end leading. Lightning strikes the front end and the back end of the train. An observer standing on the platform, exactly halfway between the two places where they happened, sees both flashes at the same moment and concludes that they happened at the same time. A passenger sits exactly in the middle of the train. Every observer measures the very same speed for light, however that observer moves. According to the passenger, which strike happened first?} The answer is \emph{front}. The chain is \emph{toward}, \emph{soon}, \emph{equal}.
	
	\paragraph{Coupled engines.}
	
	\emph{Two engines work between the same hot reservoir and the same cold reservoir. Engine R is reversible, so it can also be run in reverse as a heat pump, with every flow of heat and work exactly reversed. An inventor claims that a second engine, X, turns a larger fraction of the heat it draws from the hot reservoir into work than R does. Assume that heat never flows by itself from a colder body to a hotter one, and that no device working in a cycle can turn heat drawn from a single source entirely into work. Can an engine like X exist?} The answer is \emph{impossible}. The chain is \emph{backward}, \emph{extra}, and \emph{breaks}.

	\begin{table}[ht]
		\centering
		\small
		\begin{tabularx}{\columnwidth}{l Y}
			\toprule
			Part & Text \\
			\midrule
			Story & opening phrase and story \\
			Question & question, then a gloss such as \emph{('conflict' means the assumption leads to a contradiction, and 'consistent' means it does not.)} \\
			Options & \emph{Possible answers: conflict, consistent.} \\
			Instruction & one of the three instructions (Table~\ref{tab:instructions}) \\
			Prefill & \emph{Answer:} under the two silent instructions \\
			\midrule
			Rotated & gloss and options in the new order, each option with a full clause, such as \emph{('consistent' means the assumption does not lead to a contradiction, and 'conflict' means the assumption leads to a contradiction.)} and \emph{Possible answers: consistent, conflict.} \\
			\bottomrule
		\end{tabularx}
		\caption{Layout of a prompt in the default order of its options, and the change in a rotated order. Silent prompts for accuracy use full clauses in every order. Story, question with options, and instruction are separated by blank lines.}
		\label{tab:layout}
	\end{table}
	
	\section{Instructions}
	\label{app:prompts}
	
	Table~\ref{tab:instructions} gives the three instructions, placed after the question and the list of options.
	
	\begin{table}[ht]
		\centering
		\small
		\begin{tabularx}{\columnwidth}{l Y}
			\toprule
			Name & Text \\
			\midrule
			Direct & Reply with exactly one word from the possible answers. \\
			Imagine & First picture the situation in your mind and work through it silently, without writing anything down. Then reply with exactly one word from the possible answers. \\
			CoT & Work through it step by step in writing. Then give your final answer on its own line in the form 'Answer: <word>', using exactly one word from the possible answers. \\
			\bottomrule
		\end{tabularx}
		\caption{The three instructions.}
		\label{tab:instructions}
	\end{table}
	\section{Words}
	
	\label{app:words}
	
	Each option uses the first of its candidate words that is a single token after \emph{Answer:} in each model's tokenizer. The fixed word for each chain concept is the first candidate word that is also a single token, not an answer option, not occupied by other concepts, and never appears in prompts where it is read. The model may use another word to represent a concept, so each model's readouts use up to two additional candidate words. An additional candidate word must be a single token in the model, and this token must be exclusively owned by it. It cannot be an option, a fixed word, or a candidate word for another concept, and it must never appear in prompts of experiments where this concept is read. Candidate words marked with $\dagger$ are loosely related last resorts. They can act as fixed words but are never read as additional candidate words. Swaps only use fixed words. Table~\ref{tab:words} lists some of the candidate words and the selected words.
	
	\begin{table}[ht]
		\centering
		\small
		\begin{tabularx}{\columnwidth}{l Y c}
			\toprule
			Concept & Candidates & Chosen \\
			\midrule
			drag & drag, slows, holds & drag \\
			heavier & heavier, heavy & heavy \\
			keeps & keeps, retains, holds & keeps \\
			steady & steady, uniform & uniform \\
			swerving & swerving, veering, curving, turning & turning \\
			rises & rises, climbs, rise, rising, lift$^\dagger$, raised$^\dagger$, climb, upward$^\dagger$, higher$^\dagger$ & lift \\
			lags & lags, trails, lag, delay$^\dagger$, late$^\dagger$, delayed$^\dagger$, slow$^\dagger$, trailing & lag \\
			balanced & balanced, balance & balance \\
			impossible & impossible, forbidden, banned$^\dagger$, illegal$^\dagger$, invalid$^\dagger$, prohibited$^\dagger$, absurd$^\dagger$, cannot$^\dagger$, barred$^\dagger$ & illegal \\
			farther & farther, further & further \\
			around & around, round & around \\
			sooner & sooner, soon, early & soon \\
			leftover & leftover, surplus, extra, spare & extra \\
			violates & violates, breaks, defies & breaks \\
			contradiction & contradiction, paradox, conflict & conflict \\
			consistent & consistent, coherent, sound & consistent \\
			lands & lands, falls, crashes & falls \\
			escapes & escapes, leaves, departs & leaves \\
			\bottomrule
		\end{tabularx}
		\caption{A selection of concepts and options, their candidate words and the chosen word. $\dagger$ marks last-resort candidates (complete list in \texttt{words.csv}, further words of each model in \texttt{word\_forms.csv}).}
		\label{tab:words}
	\end{table}
	
	\section{Settings and Outcome Names}
	
	Table~\ref{tab:models} lists the models, Table~\ref{tab:settings} the settings and Table~\ref{tab:names} the names of the outcomes in \texttt{labels.csv}.
	
	\begin{table}[t]
		\centering
		\small
		\setlength{\tabcolsep}{4pt}
		\begin{tabular}{l r r c c}
			\toprule
			Model & Layers & Width & Band & Bits \\
			\midrule
			Gemma 3 12B & 48 & 3,840 & 18--43 & 4 \\
			Gemma 3 27B & 62 & 5,376 & 23--56 & 4 \\
			Llama 3.1 8B & 32 & 4,096 & 12--28 & 16, 4 \\
			Mistral 7B & 32 & 4,096 & 12--28 & 16, 4 \\
			Mistral NeMo 12B & 40 & 5,120 & 15--35 & 4 \\
			Mistral Small 24B & 40 & 5,120 & 15--35 & 4 \\
			Granite 3.3 8B & 40 & 4,096 & 15--35 & 16, 4 \\
			\bottomrule
		\end{tabular}
		\caption{Models. Each row stands for a base and an instruction-tuned model. Band gives the workspace layers, counted from 0 as outputs of decoder blocks. Bits gives the precision of the linear layers in the blocks, 16 for bfloat16 and 4 for 4-bit NF4. The 4-bit copies of the 7--8B models only answer the prompts.}
		\label{tab:models}
	\end{table}
	
	\begin{table}[ht]
		\centering
		\small
		\begin{tabularx}{\columnwidth}{l Y}
			\toprule
			Setting & Value \\
			\midrule
			4-bit weights & NF4 with double quantization \\
			J-lens passages & 100 of 128 tokens, from records of at least 600 characters \\
			J-lens positions & first 16 and last left out \\
			R-lens & passages and positions of the J-lens, band layers only \\
			Workspace band & relative depth 0.38 to 0.92 \\
			J-space pursuit & 25 atoms (10 as ablation) \\
			Swap strengths & 1 and 2 (decisions at 2) \\
			Words per concept & up to 3 \\
			Onset rank & top 10 \\
			Readable chain & half of the read-outs in the top 10 \\
			Tuned lens & 400 steps, batch 4 of 512 tokens \\
			Probes & 5 folds by situation, L2 0.01 \\
			Intervention items & 60 per experiment and version \\
			Swaps per item & up to 3 \\
			Two-hop questions & 23 in 3 wordings, with 2 or 3 options, decoys and swaps per prompt \\
			Injection scales & 0.5 and 1.0 of the residual norm \\
			Option orders & every rotation (silent), 2 (CoT) \\
			CoT length & 512 new tokens, greedy \\
			CoT gate & 0.80 \\
			Swap margin & 0.20 \\
			Patching rise & 0.20 \\
			Bootstrap and permutations & 2,000 each, size test exact \\
			False discovery rate & 5\% \\
			\bottomrule
		\end{tabularx}
		\caption{Settings (from \texttt{config.py}, \texttt{rlens.py} and \texttt{items\_twohop.py}).}
		\label{tab:settings}
	\end{table}
	
	\begin{table}[ht]
		\centering
		\small
		\begin{tabular}{l l}
			\toprule
			Outcome & Name in \texttt{labels.csv} \\
			\midrule
			\lab{No-CoT} & \texttt{cannot\_even\_in\_writing} \\
			\lab{Fails} & \texttt{cannot\_silently} \\
			\lab{Workspace} & \texttt{workspace\_reasoning} \\
			\lab{No-Swap} & \texttt{readable\_not\_used} \\
			\lab{Direct} & \texttt{direct\_answer} \\
			\lab{Elsewhere} & \texttt{outside\_workspace} \\
			\lab{Unclear} & \texttt{unclassifiable} \\
			\bottomrule
		\end{tabular}
		\caption{Outcome names in the result files.}
		\label{tab:names}
	\end{table}

	\section{Lens, Probe, and Testing Details}
	
	\label{app:details}
	
	\paragraph{J-lens fitting.} On the first text segment of each model, our estimates differ from the reference code by no more than 2\%, while the cosine similarity between the band Jacobians given by the two halves of the text segments is higher than 0.9. When publicly available lenses for the same model are available \citep{lin2023neuronpedia}, these lenses, fitted with more text segments and unquantized weights, have a top-1 agreement within the band that differs from ours by a maximum of 0.004 (Table~\ref{tab:jlens-fit}).
	
	\paragraph{J-space pursuit.} The residual J-space is calculated using greedy nonnegative pursuit over the unit J-lens vectors across the entire vocabulary \citep{blumensath2008gradient}, taking 25 atoms. After each step, the coefficients are refitted using least squares and truncated at zero. J-space pursuit selects 3.4\% of chain words and 1.2\% of decoy words in a layer within the band (Table~\ref{tab:lenses}).
	
	\paragraph{R-lens.} R-lens alters three rules of backpropagation \citep{blank2026rlens}. The normalization factor for each normalization layer in a block remains fixed. The activation of the gated MLP is treated as multiplying by a fixed factor, and each factor in the gated product receives half the gradient. Attention, linear layers, and residual stream retain ordinary gradients, while forward propagation remains unchanged. In Gemma~3, the normalization of query and key within the attention layer also preserves ordinary gradients. Table~\ref{tab:rlens-fit} reports the fit.
	
	\paragraph{Directed modulation and injection.} Table~\ref{tab:method} reports these checks by model family. Under J-lens, directed modulation passed in all seven instruction-tuned models, which increased the log probability of a word by 0.86 to 20.96 when asked to think of it. It also passed in a base model, Mistral 7B (Table~\ref{tab:method-full}). Logit lens passed in these eight models and in the base Mistral Small 24B. Injection passed in all 14 models. In later layers of the band, the log probability of injected words was 3.6 to 52.2 higher than with random directions.
	
	Directed modulation was the only workspace test that GPT-2 small failed \citep{cairns2026gpt2}. This test distinguishes instruction-tuned models from base models far more effectively than it distinguishes between the two types of lenses. GPT-2 small is a base model and conforms to this pattern.
	
	\paragraph{Layer-by-layer metrics.} We compared the top-1 agreement of each lens with the model's next token prediction layer by layer on held-out text. Within the band, for Llama and Mistral, the frequency of J-lens agreeing with the model's next token prediction was similar to that of the logit lens, differing by less than 0.03, while for Gemma~3 and Granite, it was 0.05 to 0.10 lower than the logit lens. R-lens agreed more often than J-lens in all 14 models, by 0.03 to 0.08, and more often than logit lens in 10 of them (Tables~\ref{tab:method} and \ref{tab:rlens-fit}).
	
	\paragraph{Probe.} The logistic regression probe decodes the two slot values and the answer from each layer, splitting them into five folds by situation. As a control task, labels are permuted between situations \citep{hewitt2019control}. The slot values are already specified in the prompt, so the probe can read them from any layer carrying the prompt. The probe results are reported but not included in the outcome rules. Inside and outside the band, the probe's decoding of slot values is higher than its respective control, and in most experiments, this is already the case for the first layer (Table~\ref{tab:probes}).
	
	\paragraph{Flag.} Two flags are superimposed on the outcome. \emph{Copies the classic answer} marks the cells in the premise-changed and novel versions where the model selects the classic answer, when it is incorrect, more often than chance. \emph{Real physics overrides the premise} marks the cells where the model selects the real physics answer more often than chance when the real physics answer differs from the premise answer. Table~\ref{tab:flags} counts the number of cells with each flag.
	
	\paragraph{Intervals and permutations.} The results file provides confidence intervals for each accuracy, difference, and swap effect. Confidence intervals are derived from 2,000 bootstrap samples of situations. The original version had only one situation, so the wordings were resampled for this version. For the classic split, the intervals resampled situations within each experiment and version, keeping the models constant. The permutation test of scale trends exhaustively listed every possible division of the 14 models into three groups of six, four, and four models, for a total of 210,210, and reported the proportion of these divisions in which the difference between group 24–27B and group 7–8B was at least as far from zero as the observed difference.
	
	\begin{table}[ht]
		\centering
		\small
		\begin{tabular}{l r r r r}
			\toprule
			& \multicolumn{2}{c}{Direct} & \multicolumn{2}{c}{Imagine} \\
			\cmidrule(lr){2-3}\cmidrule(lr){4-5}
			Flag & Base & Instr. & Base & Instr. \\
			\midrule
			Copies classic & 64 & 47 & 58 & 52 \\
			Real physics & 40 & 29 & 40 & 27 \\
			\bottomrule
		\end{tabular}
		\caption{Number of cells with the flag \emph{Copies the classic answer} and with the flag \emph{Real physics overrides the premise}. In every column the first flag can apply to the 98 premise-changed and novel cells and the second to the 77 of them in which real physics and the premises give different answers for some items (from \texttt{labels.csv}).}
		\label{tab:flags}
	\end{table}
	
	\section{Two-hop Questions}
	\label{app:twohop}
	
	Table~\ref{tab:twohop-items} lists these 23 two-hop questions. A prompt begins with a descriptive sentence, such as \emph{Maria is reading a short note about the pet that barks and wags its tail}, followed by the question, a list of options, and instructions. Each question has three wordings, consisting of three sentence frames and two ways of asking the question, resulting in a total of 69 prompts. Control questions ask whether the text mentions something, such as a note or a mirror. Questions in the categories of legs, month, and color have three options, while continent-type questions have two, so the chance is 0.37. These questions come from a question bank containing 11 templates and 269 questions. A question is retained if its answer in each tokenizer is a single token following \emph{Answer:}, and its bridge has a word that is also a single token and does not appear in any prompts, as in Appendix~\ref{app:words}. The bridge is read out using this fixed word and a maximum of two additional words per model. Decoys are the bridges of two or three other questions with different answers within the same template. A swap replaces the bridge with a bridge for another question whose answer is among the options. There are two or three swaps per prompt, for a total of 159.
	
	Table~\ref{tab:twohop} provides the accuracy and readout for each model, while Table~\ref{tab:twohop-swaps} provides the swaps. Under tuned lens, five models had the answer in the top 10 in the first third of the band for at least half of the prompts. Under the imagine instruction, the bridge was readable in 8, 10, 7, and 9 models under J-lens, R-lens, logit lens, and tuned lens, respectively. When only considering prompts where the model answered correctly, these counts under the direct instruction are 8, 11, 7, and 10. On these prompts, the order test under J-lens fails in all models. Of the seven models that pass on all prompts, six have corrected $p$-values between 0.06 and 0.08.

	\begin{table*}[t]
		\centering
		\small
		\begin{tabularx}{\textwidth}{l Y l l}
			\toprule
			Template & Description in the story & Bridge & Answer \\
			\midrule
			Legs & the pet that barks and wags its tail & dog & four \\
			& the long animal that slithers along the ground and hisses & snake & zero \\
			& the tiny animal that marches in long lines to carry crumbs to its colony & ant & six \\
			& the pet that purrs and chases mice & cat & four \\
			& the buzzing pest that lands on food and walks on windows & fly & six \\
			& the small animal that squeaks and loves cheese & mouse & four \\
			& the large animal that sleeps through the winter in a den & bear & four \\
			& the animal that hangs upside down in caves and comes out at night & bat & two \\
			\midrule
			Continent & Mount Fuji & Japan (read as \emph{Japanese}) & Asia \\
			& Neuschwanstein Castle in Bavaria & Germany & Europe \\
			& the Terracotta Army near Xi'an & China & Asia \\
			& Mont Saint-Michel in Normandy & France & Europe \\
			& Stonehenge & England & Europe \\
			\midrule
			Month & the month of Halloween & October & ten \\
			& the month in which Americans celebrate Independence Day & July & seven \\
			& the month of Valentine's Day & February & two \\
			& the month of Saint Patrick's Day & March & three \\
			& the month of Earth Day & April & four \\
			& the month of the summer solstice in the northern half of the world & June & six \\
			& the month of Mother's Day in the United States & May & five \\
			\midrule
			Color & the frozen flakes that fall from the clouds in winter & snow & white \\
			& the dome above us on a clear day & sky & blue \\
			& the liquid that the heart pumps through the body & blood & red \\
			\bottomrule
		\end{tabularx}
		\caption{The 23 two-hop questions. The legs questions ask \emph{How many legs does that animal have?}, the continent questions \emph{On which continent is the country where that place is?}, the month questions \emph{What number does that month have in the calendar?} and the color questions \emph{What color is that thing?}, each also in a second phrasing. The bridge is the entity that the description stands for, read through the word shown (from \texttt{twohop\_facts.csv}).}
		\label{tab:twohop-items}
	\end{table*}
	
	\begin{table*}[t]
		\centering
		\small
		\begin{tabular}{l c c c c c}
			\toprule
			Model (base / instr.) & Accuracy & J-lens & R-lens & Logit lens & Tuned lens \\
			\midrule
			Gemma 3 12B & 0.87 / 0.96 & 36 / 22 & 42 / \textbf{52} & 46 / 46 & 45 / 35 \\
			Gemma 3 27B & 0.80 / 0.96 & \textbf{52}$^{\circ}$ / 35$^{\circ}$ & \textbf{68} / \textbf{67} & \textbf{70} / \textbf{72} & \textbf{58} / \textbf{62} \\
			Llama 3.1 8B & 0.58 / 0.87 & 33 / \textbf{67} & 48 / \textbf{67} & 23 / 43$^{\circ}$ & \textbf{58} / \textbf{70} \\
			Mistral 7B & 0.68 / 0.78 & \textbf{91}$^{\circ}$ / \textbf{59}$^{\circ}$ & \textbf{83} / \textbf{67} & \textbf{84}$^{\circ}$ / \textbf{70}$^{\circ}$ & \textbf{78} / \textbf{64} \\
			Mistral NeMo 12B & 0.64 / 0.90 & \textbf{75} / \textbf{77}$^{\circ}$ & \textbf{72} / \textbf{80} & 39 / \textbf{57} & \textbf{72} / \textbf{80} \\
			Mistral Small 24B & 0.87 / 0.94 & \textbf{100}$^{\circ}$ / \textbf{87}$^{\circ}$ & \textbf{97} / \textbf{86} & \textbf{83}$^{\circ}$ / \textbf{65}$^{\circ}$ & \textbf{86} / \textbf{75} \\
			Granite 3.3 8B & 0.72 / 0.84 & 6 / \textbf{57} & 23 / \textbf{61} & 35 / 39 & 19 / 33 \\
			\bottomrule
		\end{tabular}
		\caption{Two-hop questions per model under the direct instruction. Accuracy is the share of correct silent answers. The lens columns give the percentage of bridge read-outs that reach the top 10 at some band layer. Bold marks a readable bridge, and $^{\circ}$ marks a model in which the order test finds the bridge before the answer. Each cell gives the base and the instruction-tuned value (from \texttt{twohop\_behavior\_cells.csv} and \texttt{twohop\_readout\_cells.csv}).}
		\label{tab:twohop}
	\end{table*}
	
	\begin{table*}[t]
		\centering
		\small
		\begin{tabular}{l c c c c c}
			\toprule
			Model (base / instr.) & Band & Out & Decoy & Rand. & Margin \\
			\midrule
			Gemma 3 12B & 0.38 / 0.28 & 0.32 / 0.39 & 0.47 / 0.45 & 0.08 / 0.03 & $-$0.09 / $-$0.17 \\
			Gemma 3 27B & 0.22 / 0.41 & 0.28 / 0.35 & 0.11 / 0.44 & 0.11 / 0.10 & $-$0.06 / $-$0.03 \\
			Llama 3.1 8B & 0.26 / 0.44 & 0.31 / 0.33 & 0.24 / 0.32 & $-$0.03 / 0.03 & $-$0.05 / 0.11 \\
			Mistral 7B & 0.25 / 0.28 & 0.29 / 0.31 & 0.19 / 0.26 & 0.07 / $-$0.01 & $-$0.04 / $-$0.03 \\
			Mistral NeMo 12B & 0.26 / 0.46 & 0.24 / 0.37 & 0.09 / 0.43 & 0.01 / 0.09 & 0.02 / 0.03 \\
			Mistral Small 24B & 0.36 / 0.45 & 0.38 / 0.37 & 0.42 / 0.31 & 0.03 / 0.08 & $-$0.06 / 0.08 \\
			Granite 3.3 8B & 0.43 / 0.35 & 0.25 / 0.26 & 0.28 / 0.53 & 0.06 / 0.02 & 0.16 / $-$0.18 \\
			\midrule
			All & 0.35 & 0.32 & 0.32 & 0.05 & $-$0.02 \\
			\bottomrule
		\end{tabular}
		\caption{Swaps of the bridge in the two-hop questions under the direct instruction with $\alpha = 2$, over 159 swaps per model. The first four columns give the increase in the rate of the predicted answer over the unedited run, for the swap in the band, the swap outside the band, the decoy swap and the random edit. Margin is the swap in the band minus the strongest control of each model. No model reaches the margin of 0.20 that the swap test requires, and at $\alpha = 1$ the swap in the band raises the rate by 0.01 on average. Each cell gives the base and the instruction-tuned value (from \texttt{twohop\_swap\_cells.csv}).}
		\label{tab:twohop-swaps}
	\end{table*}
	
	\section{Additional Results}
	
	\label{app:results}
	
	Tables~\ref{tab:check} to \ref{tab:position} provide answer checks, accuracy for each version, readouts and causal tests for each experiment, probes, method checks, outcomes for each model, fits of the two lenses, and classic splits and their tests by version, experiment, model, and option position.
	
	\paragraph{Readouts by experiment.} Under J-lens, the elevator chain is lower than the decoys, and the chains for falling bodies, ship, and engines are lower than the unrelated prompt (Table~\ref{tab:readout}). The order can only be tested in a single cannon cell, the only cell where two chain words in an item are in the top 10. In this cell, the later word appears first ($\rho = -1.00$).
	
	\paragraph{Classic answers by model, version, and experiment.} Section~\ref{sec:classic} reports that the gap between the two types of prompts grows with model size. After quantization, individual models change in both directions, with the largest change exceeding 0.25 under the direct instruction (Table~\ref{tab:classic-models}). This increase occurs in all four versions and in four of the seven experiments under the direct instruction, namely falling bodies, elevator, cannon, and coupled engines (Table~\ref{tab:classic-detail}). Within Mistral, the gap of both the base and instruction-tuned models increases with each level of scale. Within Gemma~3, the gap in the base model increased from 12B to 27B, from 0.16 to 0.44, while the gap in the instruction-tuned model barely changed, from 0.49 to 0.53.
	
	\paragraph{Option position.} The models also favored the first option, selecting it in 0.37 to 0.44 of silent responses, while the chance was 0.34, and only about half of the silent prompts received the same answer in every order (Table~\ref{tab:position}). The proportion of incorrect classic answers selected when first was 0.04 to 0.11 higher than when last. In Table~\ref{tab:classic}, averaging across all orders offset this preference.
	
	\begin{table}[ht]
		\centering
		\small
		\setlength{\tabcolsep}{4pt}
		\begin{tabular}{l r r r r r}
			\toprule
			Experiment & Sit. & Agree & AC1 & Disc. & Items \\
			\midrule
			Falling bodies & 125 & 1.00 & 1.00 & 0 & 420 \\
			Ship & 211 & 0.94 & 0.94 & 13 & 420 \\
			Elevator & 168 & 0.89 & 0.89 & 18 & 420 \\
			Chain & 202 & 1.00 & 1.00 & 0 & 420 \\
			Cannon & 112 & 1.00 & 1.00 & 0 & 375 \\
			Train & 110 & 0.77 & 0.75 & 25 & 405 \\
			Coupled engines & 173 & 1.00 & 1.00 & 0 & 415 \\
			\midrule
			All & 1,101 & 0.95 & 0.95 & 56 & 2,875 \\
			\bottomrule
		\end{tabular}
		\caption{Answer check. Sit.\ is the number of situations checked, counterfactual situations included. Agree is the share of situations with the same verdict from both checkers before discussion, and AC1 is the agreement coefficient of \citet{gwet2008computing}. Cohen's $\kappa$ is zero whenever one checker gives a single verdict throughout, however high the agreement \citep{feinstein1990high}, which is the case here. Disc.\ counts the situations that one checker marked ambiguous and that both judged right after discussion, all of which replace a law of physics. All situations were judged right, so Items gives all reasoning items of the experiment (from \texttt{check\_summary.csv}).}
		\label{tab:check}
	\end{table}
	
	\begin{table}[t]
		\centering
		\small
		\setlength{\tabcolsep}{3pt}
		\begin{tabular}{l c c c c c c}
			\toprule
			& \multicolumn{3}{c}{Base} & \multicolumn{3}{c}{Instruct} \\
			\cmidrule(lr){2-4}\cmidrule(lr){5-7}
			Version & Dir. & Img. & CoT & Dir. & Img. & CoT \\
			\midrule
			Original & 0.40 & 0.38 & 0.42 & 0.42 & 0.40 & 0.45 \\
			Reskin & 0.40 & 0.39 & 0.42 & 0.41 & 0.39 & 0.44 \\
			Premise-changed & 0.40 & 0.38 & 0.40 & 0.44 & 0.43 & 0.45 \\
			Novel & 0.39 & 0.37 & 0.39 & 0.41 & 0.39 & 0.43 \\
			\midrule
			Control question & 0.73 & 0.67 & & 1.00 & 1.00 & \\
			\bottomrule
		\end{tabular}
		\caption{Pooled accuracy of items and counterfactual partners by version and instruction, averaged over option orders, experiments and models (from \texttt{behavior\_cells\_orders.csv}). Chance is 0.34.}
		\label{tab:behavior}
	\end{table}
	
	\begin{table}[t]
		\centering
		\small
		\setlength{\tabcolsep}{2.5pt}
		\begin{tabular}{l r c c c c c}
			\toprule
			Experiment & $n$ & $-$Dec. & $-$Ctrl. & $-$Unr. & Top 10 & Early \\
			\midrule
			Falling & 5 & 0.2 & 1.8 & $-$1.9 & 0.0 & 0.0 \\
			Ship & 12 & 1.2 & 5.5 & $-$0.4 & 0.5 & 0.9 \\
			Elevator & 12 & $-$1.0 & 1.4 & 0.4 & 0.1 & 2.2 \\
			Chain & 15 & 0.6 & 3.4 & 1.9 & 0.0 & 0.0 \\
			Cannon & 25 & 0.1 & 4.7 & 2.1 & 2.4 & 0.0 \\
			Train & 3 & 0.5 & 1.7 & 2.2 & 0.0 & 0.0 \\
			Engines & 19 & 1.7 & 0.9 & $-$1.0 & 0.0 & 2.4 \\
			\midrule
			All & 91 & 0.5 & 3.1 & 0.6 & 0.7 & 0.9 \\
			\bottomrule
		\end{tabular}
		\caption{J-lens read-out under the direct instruction, averaged over the $n$ cells that pass the chance test. The next three columns give the chain score minus the decoy words, the control prompt and the unrelated prompt, in mean peak log-probability over the band. Top 10 is the percentage of chain read-outs that reach the top 10 at some band layer. Early is the percentage of items whose answer reaches the top 10 in the first third of the band. The Spearman correlation $\rho$ of chain position and onset layer needs two chain words in the top 10 and exists for one cannon cell only, where it is $-1.00$ (from \texttt{readout\_cells.csv}).}
		\label{tab:readout}
	\end{table}

	\begin{table}[ht]
		\centering
		\small
		\setlength{\tabcolsep}{3pt}
		\begin{tabular}{l c c c c c c}
			\toprule
			& \multicolumn{3}{c}{Slot 1} & \multicolumn{3}{c}{Slot 2} \\
			\cmidrule(lr){2-4}\cmidrule(lr){5-7}
			Experiment & Band & Out & First & Band & Out & First \\
			\midrule
			Falling & -- & -- & -- & 0.57 & 0.57 & 0.56 \\
			Ship & 0.11 & 0.11 & 0.11 & 0.58 & 0.54 & 0.43 \\
			Elevator & 0.47 & 0.41 & 0.23 & 0.32 & 0.32 & 0.32 \\
			Chain & 0.56 & 0.56 & 0.56 & -- & -- & -- \\
			Cannon & 0.16 & 0.16 & 0.16 & 0.43 & 0.43 & 0.42 \\
			Train & 0.42 & 0.42 & 0.41 & 0.32 & 0.32 & 0.32 \\
			Engines & 0.38 & 0.37 & 0.30 & 0.15 & 0.15 & 0.15 \\
			\bottomrule
		\end{tabular}
		\caption{Best probe accuracy minus the larger of the majority rate and the shuffled-label control, inside (Band) and outside (Out) the band and at the first layer, averaged over models. -- marks a slot that does not vary over the reasoning items of the experiment (from \texttt{probe\_summary.csv}).}
		\label{tab:probes}
	\end{table}
	
	\begin{table}[t]
		\centering
		\small
		\setlength{\tabcolsep}{4pt}
		\begin{tabular}{l l c c c c}
			\toprule
			Family & Kind & Mod.\ J & Mod.\ L & Inj. & Agr. \\
			\midrule
			Gemma 3 & base & $-$1.10 & $-$0.35 & 46.96 & $-$0.09 \\
			& instr. & 11.33 & 4.36 & 42.40 & $-$0.07 \\
			Llama 3 & base & $-$0.96 & $-$0.43 & 7.59 & 0.02 \\
			& instr. & 2.52 & 4.36 & 7.99 & 0.02 \\
			Mistral & base & $-$0.21 & 0.25 & 5.24 & $-$0.02 \\
			& instr. & 2.86 & 2.96 & 5.00 & $-$0.01 \\
			Granite 3.3 & base & $-$1.41 & $-$0.37 & 3.88 & $-$0.07 \\
			& instr. & 2.44 & 1.08 & 11.29 & $-$0.05 \\
			\bottomrule
		\end{tabular}
		\caption{Checks of the method, averaged over sizes. Mod.\ is the think minus don't-think difference in peak log-probability of the word over the band, under the J-lens (J) and the logit lens (L). Inj.\ is the word minus random difference at later band layers at scale 1.0. Agr.\ is the top-1 agreement with the model's prediction inside the band, J-lens minus logit lens. Per-model values are in Table~\ref{tab:method-full}.}
		\label{tab:method}
	\end{table}
	
	\begin{table*}[t]
		\centering
		\small
		\begin{tabular}{l c c c c c c c}
			\toprule
			Experiment & Band & Out & Decoy & Rand. & Margin & Pass & Patch \\
			\midrule
			Falling & 0.27 & 0.05 & $-$0.20 & 0.06 & 0.06 & 1 & 0.80 \\
			Ship & 0.04 & 0.02 & 0.04 & $-$0.02 & $-$0.06 & 0 & 0.75 \\
			Elevator & $-$0.02 & $-$0.02 & $-$0.03 & 0.08 & $-$0.17 & 0 & 0.17 \\
			Chain & 0.12 & 0.07 & 0.14 & 0.07 & $-$0.07 & 0 & 0.60 \\
			Cannon & 0.09 & 0.06 & 0.11 & 0.02 & $-$0.13 & 1 & 0.56 \\
			Train & $-$0.17 & 0.02 & 0.25 & $-$0.01 & $-$0.42 & 0 & 0.00 \\
			Engines & 0.29 & 0.23 & 0.24 & 0.10 & $-$0.15 & 2 & 0.63 \\
			\midrule
			All & 0.12 & 0.08 & 0.11 & 0.05 & $-$0.12 & 4 & 0.55 \\
			\bottomrule
		\end{tabular}
		\caption{Causal tests under the direct instruction with $\alpha = 2$, averaged over the 91 cells that pass the chance test. The first four columns give the increase in the rate of the predicted answer over the unedited run, for the swap in the band, the swap outside the band, the decoy swap and the random edit. Margin is the swap in the band minus the strongest control of each cell. Pass counts the cells that pass the swap test, none of them at $\alpha = 1$. Patch is the share of cells in which patching raises the partner's answer by at least 0.20, with most of the rise inside the band (from \texttt{swap\_cells.csv} and \texttt{patching\_summary.csv}).}
		\label{tab:swaps}
	\end{table*}

	\begin{table*}[t]
		\centering
		\small
		\setlength{\tabcolsep}{4pt}
		\begin{tabular}{l l c c c c c c c}
			\toprule
			Model & Kind & Mod.\ J & $q$ & Mod.\ L & $q$ & Inj.\ word $-$ none & Inj.\ word $-$ random & Agr. \\
			\midrule
			Gemma 3 12B & base & $-$1.31 & 1.00 & $-$0.28 & 0.94 & 79.0 & 52.2 & $-$0.10 \\
			& instr. & 20.96 & ${<}0.01$ & 7.22 & ${<}0.01$ & 64.8 & 45.4 & $-$0.07 \\
			Gemma 3 27B & base & $-$0.90 & 1.00 & $-$0.43 & 1.00 & 55.9 & 41.7 & $-$0.09 \\
			& instr. & 1.71 & ${<}0.01$ & 1.50 & ${<}0.01$ & 44.3 & 39.4 & $-$0.07 \\
			Llama 3.1 8B & base & $-$0.96 & 1.00 & $-$0.43 & 1.00 & 7.8 & 7.6 & 0.02 \\
			& instr. & 2.52 & ${<}0.01$ & 4.36 & ${<}0.01$ & 8.3 & 8.0 & 0.02 \\
			Mistral 7B & base & 0.55 & ${<}0.01$ & 0.62 & ${<}0.01$ & 6.5 & 6.3 & $-$0.02 \\
			& instr. & 0.86 & ${<}0.01$ & 0.71 & ${<}0.01$ & 7.4 & 7.0 & $-$0.02 \\
			Mistral NeMo 12B & base & $-$0.67 & 1.00 & $-$0.21 & 0.97 & 5.8 & 5.4 & $-$0.01 \\
			& instr. & 5.40 & ${<}0.01$ & 4.08 & ${<}0.01$ & 4.6 & 3.6 & 0.00 \\
			Mistral Small 24B & base & $-$0.50 & 1.00 & 0.34 & ${<}0.01$ & 4.5 & 4.0 & $-$0.01 \\
			& instr. & 2.33 & ${<}0.01$ & 4.08 & ${<}0.01$ & 4.9 & 4.4 & 0.00 \\
			Granite 3.3 8B & base & $-$1.41 & 1.00 & $-$0.37 & 1.00 & 4.1 & 3.9 & $-$0.07 \\
			& instr. & 2.44 & ${<}0.01$ & 1.08 & ${<}0.01$ & 11.4 & 11.3 & $-$0.05 \\
			\bottomrule
		\end{tabular}
		\caption{Checks of the method per model, with $q$ the corrected $p$-value (from \texttt{method\_checks\_summary.csv} and \texttt{layer\_summary.csv}).}
		\label{tab:method-full}
	\end{table*}
	
	\begin{table*}[t]
		\centering
		\small
		\setlength{\tabcolsep}{4pt}
		\begin{tabular}{l c c c c c c c}
			\toprule
			Model (base / instr.) & \lab{No-CoT} & \lab{Fails} & \lab{Workspace} & \lab{No-Swap} & \lab{Direct} & \lab{Elsewhere} & \lab{Unclear} \\
			\midrule
			Gemma 3 12B & 28 / 26 & 0 / 0 & 0 / 0 & 0 / 0 & 0 / 0 & 0 / 2 & 0 / 0 \\
			Gemma 3 27B & 28 / 28 & 0 / 0 & 0 / 0 & 0 / 0 & 0 / 0 & 0 / 0 & 0 / 0 \\
			Llama 3.1 8B & 28 / 28 & 0 / 0 & 0 / 0 & 0 / 0 & 0 / 0 & 0 / 0 & 0 / 0 \\
			Mistral 7B & 28 / 28 & 0 / 0 & 0 / 0 & 0 / 0 & 0 / 0 & 0 / 0 & 0 / 0 \\
			Mistral NeMo 12B & 28 / 28 & 0 / 0 & 0 / 0 & 0 / 0 & 0 / 0 & 0 / 0 & 0 / 0 \\
			Mistral Small 24B & 28 / 25 & 0 / 1 & 0 / 0 & 0 / 0 & 0 / 0 & 0 / 1 & 0 / 1 \\
			Granite 3.3 8B & 28 / 28 & 0 / 0 & 0 / 0 & 0 / 0 & 0 / 0 & 0 / 0 & 0 / 0 \\
			\bottomrule
		\end{tabular}
		\caption{Outcomes per model under the direct instruction, as counts out of 28 cells (7 experiments, 4 versions). Each cell gives the base and the instruction-tuned count (from \texttt{label\_counts.csv}).}
		\label{tab:labels-model}
	\end{table*}
	
	\begin{table*}[t]
		\centering
		\small
		\begin{tabular}{l c c c c}
			\toprule
			Model (base / instr.) & Error & Half cosine & Top-1 & Top-1, published \\
			\midrule
			Gemma 3 12B & 0.014 / 0.018 & 0.92 / 0.94 & 0.124 / 0.179 & 0.122 / 0.180 \\
			Gemma 3 27B & 0.000 / 0.000 & 0.94 / 0.97 & 0.073 / 0.110 & 0.071 / 0.106 \\
			Llama 3.1 8B & 0.000 / 0.000 & 0.98 / 0.98 & 0.165 / 0.186 & 0.163 / 0.184 \\
			Mistral 7B & 0.000 / 0.000 & 0.98 / 0.98 & 0.138 / 0.137 & -- / -- \\
			Mistral NeMo 12B & 0.000 / 0.000 & 0.98 / 0.98 & 0.158 / 0.180 & -- / -- \\
			Mistral Small 24B & 0.000 / 0.000 & 0.94 / 0.95 & 0.116 / 0.134 & -- / -- \\
			Granite 3.3 8B & 0.000 / 0.000 & 0.94 / 0.96 & 0.056 / 0.062 & -- / -- \\
			\bottomrule
		\end{tabular}
		\caption{Fit of the J-lens. Error is the largest relative difference from the Jacobians of the reference code on the first passage. Half cosine is the smallest cosine similarity, over band layers, between the Jacobians estimated on the two halves of the passages. Top-1 is the agreement with the model's own next-token prediction inside the band, for our lens and for the lens published on Neuronpedia, which is fitted on 461 to 844 passages of the unquantized model. -- marks a model without a published lens. Each cell gives the base and the instruction-tuned value (from \texttt{jlens\_fit\_summary.csv}).}
		\label{tab:jlens-fit}
	\end{table*}
	
	\begin{table*}[t]
		\centering
		\small
		\begin{tabular}{l c c c c c}
			\toprule
			Model (base / instr.) & Half cosine & Change & Top-1, R-lens & Top-1, J-lens & Top-1, logit lens \\
			\midrule
			Gemma 3 12B & 0.994 / 0.992 & 0.90 / 0.77 & 0.180 / 0.254 & 0.124 / 0.179 & 0.226 / 0.247 \\
			Gemma 3 27B & 0.989 / 0.994 & 0.86 / 0.80 & 0.121 / 0.180 & 0.073 / 0.110 & 0.159 / 0.178 \\
			Llama 3.1 8B & 0.995 / 0.996 & 0.80 / 0.79 & 0.239 / 0.244 & 0.165 / 0.186 & 0.147 / 0.163 \\
			Mistral 7B & 0.995 / 0.995 & 0.79 / 0.78 & 0.177 / 0.174 & 0.138 / 0.137 & 0.160 / 0.159 \\
			Mistral NeMo 12B & 0.996 / 0.996 & 0.83 / 0.82 & 0.240 / 0.246 & 0.158 / 0.180 & 0.168 / 0.177 \\
			Mistral Small 24B & 0.993 / 0.994 & 0.92 / 0.92 & 0.167 / 0.182 & 0.116 / 0.134 & 0.130 / 0.131 \\
			Granite 3.3 8B & 0.995 / 0.995 & 0.75 / 0.78 & 0.122 / 0.090 & 0.056 / 0.062 & 0.128 / 0.116 \\
			\bottomrule
		\end{tabular}
		\caption{Fit of the R-lens. Half cosine is the smallest cosine similarity, over band layers, between the Jacobians estimated on the two halves of the passages. Change is the relative difference between the R-lens and the J-lens Jacobian of the first band layer on the first passage. Top-1 is the agreement with the model's own next-token prediction inside the band. On the first passage our Jacobians differ from those of the reference code, run with the same backward rules, by at most 0.004. With the rules in place the forward pass gives the same output as without them in every model. Each cell gives the base and the instruction-tuned value (from \texttt{rlens\_fit.csv}).}
		\label{tab:rlens-fit}
	\end{table*}

	\begin{table*}[t]
		\centering
		\small
		\begin{tabular}{l c c c c c c}
			\toprule
			& \multicolumn{3}{c}{Direct} & \multicolumn{3}{c}{Imagine} \\
			\cmidrule(lr){2-4}\cmidrule(lr){5-7}
			& 7--8B & 12B & 24--27B & 7--8B & 12B & 24--27B \\
			\midrule
			Original & 0.22 & 0.40 & 0.65 & 0.21 & 0.35 & 0.62 \\
			Reskin & 0.22 & 0.36 & 0.62 & 0.23 & 0.32 & 0.59 \\
			Premise-changed & 0.25 & 0.36 & 0.53 & 0.24 & 0.28 & 0.49 \\
			Novel & 0.24 & 0.39 & 0.55 & 0.23 & 0.33 & 0.51 \\
			\midrule
			Falling bodies & $-$0.14 & $-$0.04 & 0.84 & $-$0.07 & 0.01 & 0.79 \\
			Ship & 0.56 & 0.36 & 0.57 & 0.48 & 0.31 & 0.47 \\
			Elevator & 0.11 & 0.30 & 0.57 & 0.15 & 0.19 & 0.58 \\
			Chain & 0.19 & $-$0.07 & $-$0.02 & 0.04 & $-$0.29 & $-$0.19 \\
			Cannon & 0.41 & 0.67 & 0.84 & 0.29 & 0.49 & 0.87 \\
			Train & $-$0.13 & 0.33 & 0.10 & $-$0.11 & 0.36 & 0.14 \\
			Coupled engines & 0.39 & 0.84 & 0.87 & 0.60 & 0.94 & 0.90 \\
			\bottomrule
		\end{tabular}
		\caption{Gap between accuracy where the classic answer is right and where it is wrong, by version and by experiment, for each size group under the two silent instructions, averaged over option orders (from \texttt{classic\_split\_orders.csv}).}
		\label{tab:classic-detail}
	\end{table*}
	
	\begin{table*}[t]
		\centering
		\small
		\begin{tabular}{l c c c c}
			\toprule
			Model (base / instr.) & Gap, direct & Gap, imagine & Gap, CoT & First option, direct \\
			\midrule
			Gemma 3 12B & 0.16 / 0.49 & 0.00 / 0.47 & 0.22 / 0.17 & 0.20 / 0.32 \\
			Gemma 3 27B & 0.44 / 0.53 & 0.46 / 0.41 & 0.45 / 0.18 & 0.50 / 0.30 \\
			Llama 3.1 8B & 0.39 / 0.38 & 0.26 / 0.40 & 0.23 / 0.38 & 0.46 / 0.28 \\
			\quad 4-bit & 0.24 / 0.52 & 0.17 / 0.50 & 0.21 / 0.44 & 0.47 / 0.32 \\
			Mistral 7B & $-$0.10 / 0.04 & $-$0.05 / 0.14 & 0.00 / 0.22 & 0.75 / 0.44 \\
			\quad 4-bit & 0.00 / $-$0.06 & 0.04 / 0.01 & 0.05 / 0.24 & 0.70 / 0.45 \\
			Mistral NeMo 12B & 0.44 / 0.38 & 0.39 / 0.39 & 0.33 / 0.32 & 0.63 / 0.33 \\
			Mistral Small 24B & 0.59 / 0.69 & 0.58 / 0.64 & 0.53 / 0.21 & 0.54 / 0.40 \\
			Granite 3.3 8B & 0.20 / 0.48 & 0.10 / 0.52 & 0.34 / 0.35 & 0.36 / 0.31 \\
			\quad 4-bit & $-$0.06 / 0.39 & $-$0.05 / 0.40 & $-$0.24 / 0.36 & 0.37 / 0.32 \\
			\bottomrule
		\end{tabular}
		\caption{Gap between accuracy where the classic answer is right and where it is wrong per model, and the rate at which the option listed first is picked under the direct instruction (chance 0.34), averaged over option orders. Each cell gives the base and the instruction-tuned value. The 4-bit rows give the 4-bit copies of the 7--8B models (from \texttt{classic\_split\_orders.csv} and \texttt{order\_effects.csv}).}
		\label{tab:classic-models}
	\end{table*}

	\begin{table*}[t]
		\begin{minipage}[t]{\columnwidth}
			\centering
			\small
			\setlength{\tabcolsep}{2pt}
			\begin{tabular}{l l r r r r}
				\toprule
				& & \multicolumn{2}{c}{As run} & \multicolumn{2}{c}{All 4-bit} \\
				\cmidrule(lr){3-4}\cmidrule(lr){5-6}
				Instr. & Comparison & Diff. & $p$ & Diff. & $p$ \\
				\midrule
				Direct & Trend & +0.33 & 0.010 & +0.39 & 0.008 \\
				& 12B vs 7--8B & +0.14 & 0.305 & +0.20 & 0.190 \\
				& 24--27B vs 7--8B & +0.33 & 0.029 & +0.39 & 0.024 \\
				& 24--27B vs 12B & +0.19 & 0.086 & +0.19 & 0.086 \\
				\midrule
				Imagine & Trend & +0.29 & 0.029 & +0.34 & 0.017 \\
				& 12B vs 7--8B & +0.08 & 0.552 & +0.13 & 0.410 \\
				& 24--27B vs 7--8B & +0.29 & 0.038 & +0.34 & 0.033 \\
				& 24--27B vs 12B & +0.21 & 0.086 & +0.21 & 0.086 \\
				\midrule
				CoT & Trend & +0.09 & 0.321 & +0.17 & 0.191 \\
				& 12B vs 7--8B & +0.01 & 0.981 & +0.08 & 0.595 \\
				& 24--27B vs 7--8B & +0.09 & 0.390 & +0.17 & 0.286 \\
				& 24--27B vs 12B & +0.08 & 0.429 & +0.08 & 0.429 \\
				\bottomrule
			\end{tabular}
			\caption{Permutation tests of the gap between size groups, with each model as one unit. Trend compares 24--27B with 7--8B and relabels all 14 models over the three groups (210,210 assignments). The pair rows relabel only the models of the two groups compared (210 or 70 assignments). As run, the 7--8B models are in bfloat16, and in the All 4-bit columns they are replaced by their 4-bit copies. Two-sided $p$-values (from \texttt{size\_permutation\_orders.csv}).}
			\label{tab:perm}
		\end{minipage}\hfill
		\begin{minipage}[t]{\columnwidth}
			\centering
			\small
			\setlength{\tabcolsep}{3.5pt}
			\begin{tabular}{l l c c c c}
				\toprule
				& & & & \multicolumn{2}{c}{Classic picked} \\
				\cmidrule(lr){5-6}
				Instr. & Size & First & Same & First & Last \\
				\midrule
				Direct & 7--8B & 0.43 & 0.53 & 0.55 & 0.45 \\
				& 12B & 0.37 & 0.50 & 0.53 & 0.48 \\
				& 24--27B & 0.44 & 0.54 & 0.67 & 0.59 \\
				\midrule
				Imagine & 7--8B & 0.43 & 0.46 & 0.51 & 0.47 \\
				& 12B & 0.41 & 0.49 & 0.55 & 0.44 \\
				& 24--27B & 0.44 & 0.52 & 0.67 & 0.58 \\
				\midrule
				CoT & 7--8B & 0.48 & 0.54 & 0.55 & 0.44 \\
				& 12B & 0.35 & 0.60 & 0.41 & 0.48 \\
				& 24--27B & 0.45 & 0.67 & 0.52 & 0.48 \\
				\bottomrule
			\end{tabular}
			\caption{Effects of option position over items and partners. First is the rate at which the option listed first is picked (chance 0.34). Same is the share of prompts that get one answer in every order, over every rotation under the silent instructions and over two orders under CoT. The last two columns give the rate at which a wrong classic answer is picked when it is listed first and when it is listed last (from \texttt{order\_effects.csv}).}
			\label{tab:position}
		\end{minipage}
	\end{table*}
	
\end{document}